%% file: main.tex
\pdfoutput=1
\documentclass[pdflatex,sn-mathphys-num]{sn-jnl}

\usepackage[T1]{fontenc}
\usepackage{graphicx}
\usepackage{amsmath,amssymb,amsfonts}
\usepackage{booktabs}
\usepackage{tabularx}
\usepackage{array}
\usepackage{multirow}
\usepackage[section,below]{placeins}
\usepackage{manyfoot}
\usepackage{xcolor}
\usepackage{hyperref}
\hypersetup{pdftitle={Cross-solver multibody modelling and verification with language-model agents}, pdfauthor={Zhilu Qi, Zhiwen Xiao, Gexue Ren}}
\usepackage{geometry}
\begin{document}

\title[Cross-solver multibody modelling with LLM agents]{Cross-solver multibody modelling and verification with language-model agents}

\author[1]{\fnm{Zhilu} \sur{Qi}}
\author*[1]{\fnm{Zhiwen} \sur{Xiao}}\email{xiaozw21@tsinghua.org.cn}
\author[1]{\fnm{Gexue} \sur{Ren}}

\affil[1]{\orgdiv{School of Aerospace Engineering}, \orgname{Tsinghua University}, \orgaddress{\city{Beijing}, \postcode{100084}, \country{China}}}

\abstract{Multibody dynamics models are routinely exchanged across maximal-coordinate differential-algebraic engines, minimal-coordinate recursive formulations, and symbolic network tools whose reference frames, inertia conventions, and constraint representations differ substantially. When language-model agents write or convert solver inputs directly from memory, they often introduce syntax errors, convention mismatches, and unverified dynamics. Existing neutral formats provide neither machine-checkable approximation assumptions nor agent lookup guidance, whereas recent multibody language-model studies focus on single-solver code generation. This article presents a cross-solver multibody domain skill organizing modelling, translation, and verification into a closed four-stage workflow. Rather than emitting solver-specific files directly, the agent queries a read-only semantic catalogue, authors a solver-neutral rigid-body model checked for initial kinematic closure, projects it forward under explicit realization contracts and refusal boundaries, and verifies centre-of-mass positions and spatial orientations. The conversion layer achieves sub-micrometre median agreement on exact-contract elementary laws and meets position, orientation, and archival energy criteria across multibody assemblies and IFToMM benchmarks spanning five solvers. Agent evaluations combining component removals, an open-weight sweep, and failure analyses confirm the value of catalogue and workflow guidance while identifying multi-step tool execution and spatial assembly as the main open-weight bottlenecks.}


\maketitle

\section{Introduction}
\label{sec:intro}

Computational multibody system (MBS) dynamics underpins aerospace deployables, automotive suspensions, robotics, and high-speed machinery~\cite{Schiehlen1997Roots,Schiehlen2007Trends,Shabana2020,Bauchau2011}. In engineering practice, models rarely remain within a single software package. Maximal-coordinate differential-algebraic equation (DAE) engines such as MSC~Adams~\cite{Orlandea1977Adams,AdamsSolverManual}, proprietary in-house DAE solvers, Exudyn~\cite{Gerstmayr2024Exudyn}, and MBDyn~\cite{Masarati2014MBDyn} enforce algebraic loop closure and overconstrained topologies directly on the constrained manifold; minimal-coordinate recursive engines such as MuJoCo~\cite{Todorov2012MuJoCo,Erez2015Robotics,MuJoCoDoc} favour $O(n)$ tree-sparse factorization and efficient regularized time-stepping; and symbolic reduction tools such as Simscape Multibody~\cite{SimscapeMultibodyManual} and Modelica~\cite{Otter2003Modelica} embed reduced dynamics inside acausal networks. Converting a mechanism across these environments---both for cross-team reuse and for independent verification and validation (V\&V) across distinct mathematical formulations~\cite{OberkampfRoy2010}---remains tedious and error-prone because each solver adopts its own inertia conventions, orientation charts, loop-closure rules, and solver options.

Recent studies in \emph{Multibody System Dynamics} and adjacent journals show that large language models (LLMs) can generate runnable simulation scripts for individual solvers, spanning Exudyn and SciPy~\cite{Gerstmayr2024LLM}, self-validated rigid and flexible Exudyn benchmarks~\cite{Moltner2026SelfValidation,Gerstmayr2026MecEng}, fine-tuned PyChrono code~\cite{Wang2026ChronoLLM}, and retrieval-augmented assistance for closed-source particle software~\cite{Baumann2026RAG}. Parallel work in computer-aided engineering (CAE) demonstrates that pairing a general tool-using agent harness with curated documentation and modular domain skills substantially improves reliability over ad-hoc prompting~\cite{Shi2026CAEHarness,Chandrasekhar2026MESkills}. Nevertheless, extending language-model agents from single-solver script generation to \emph{cross-solver multibody modelling, file translation, and verification} faces three obstacles that single-solver prompting and classical neutral schemas~\cite{Vidal2005MechXML,Gonzalez2007Interoperability,KortelainenMikkola2010,KortelainenMikkola2013} leave unresolved. First, sign, ordering, and frame conventions are scattered across vendor manuals, so a single omitted minus sign corrupts three-dimensional motion without raising a parser error. Second, when a target solver lacks an exact equivalent for a mechanical element, unannounced approximations such as regularized cut joints or small-angle bushings can alter the simulated physics without warning. Third, existing workflows lack an automated manifold-consistent verification loop that returns clear numerical diagnostics to the agent.

\begin{figure}[t]
  \centering
  \includegraphics{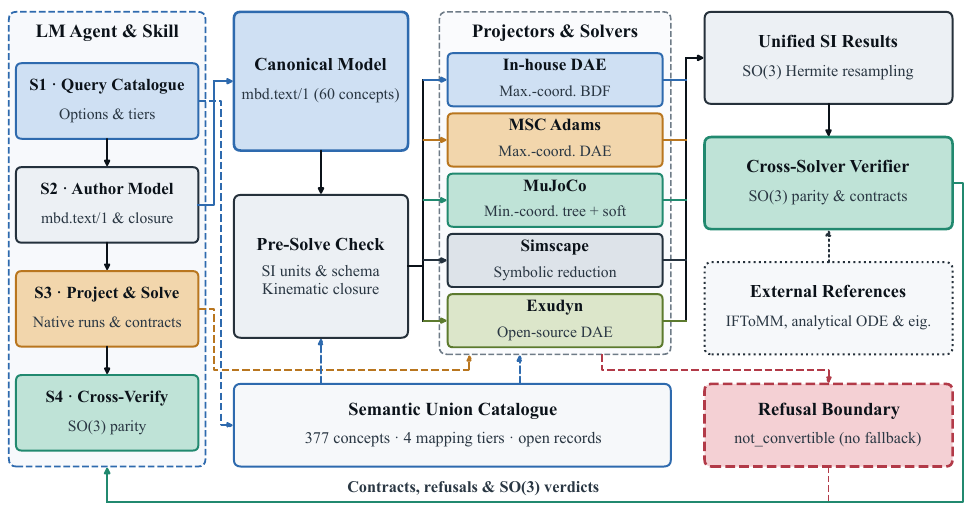}
  \caption{Closed-loop cross-solver multibody modelling, translation, and verification architecture. A language-model agent executes four procedural stages (\texttt{S1}~catalogue lookup, \texttt{S2}~canonical \texttt{mbd.text/1} authoring under pre-solve closure checks, \texttt{S3}~contracted forward projection and native execution, and \texttt{S4}~spatial $SO(3)$ cross-verification). Four catalogued projectors and the open-source Exudyn IR projector record per-element realization contracts or terminate unsupported constructs at the explicit refusal boundary (\texttt{not\_convertible}); dashed paths denote catalogue queries and refusals, and the lower feedback path returns contracts, refusals, and $SO(3)$ verdicts to the agent.}
  \label{fig:arch}
\end{figure}

To address these obstacles, this article develops a cross-solver multibody domain skill (\texttt{multibody-backends}, Fig.~\ref{fig:arch}) and evaluates frontier and open-weight LLMs on this workflow. Instead of altering native solver algorithms or asking an LLM to write solver-specific grammars from memory, the skill decouples mechanical modelling intent from target syntax through a canonical intermediate representation (IR), \texttt{mbd.text/1}, and executes four deterministic stages (\texttt{S1}--\texttt{S4}): read-only semantic catalogue lookup, canonical model authoring under SI and initial-closure checks, contracted forward projection with explicit \texttt{not\_convertible} refusals, and cross-verification of centre-of-mass (COM) positions and spatial orientations on $SO(3)$. Forward projection spans four catalogued backends---MSC~Adams~2020, MuJoCo~3.3.3, Simscape~R2023b, and a proprietary in-house DAE solver (unseen in LLM pretraining)---alongside open-source Exudyn~1.14.6~\cite{Gerstmayr2024Exudyn}, which pairs with MuJoCo to provide a licence-free Python cross-verification path.

The remainder of this article is structured as follows. Section~\ref{sec:related} reviews language-model multibody modelling, CAE agent skills, and neutral multibody exchange formats. Section~\ref{sec:skill} presents the architecture of the cross-solver skill, covering the canonical rigid-body IR, the read-only semantic catalogue, contracted forward projection, and $SO(3)$ pose verification. Section~\ref{sec:verifier_val} verifies the numerical accuracy and contract boundaries of the conversion layer across elementary laws, multibody assemblies, and IFToMM benchmarks before evaluating agents. Section~\ref{sec:llm} forms the core empirical study, evaluating frontier and open-weight language-model agents through trigger-routing checks, component-removal ablations, a 16-model open-weight sweep, and mechanistic failure analyses. Section~\ref{sec:discussion} synthesizes engineering implications for agentic multibody workflows and examines threats to validity, and Section~\ref{sec:conclusions} summarizes the conclusions and outlook.

\section{Related Work}
\label{sec:related}

Table~\ref{tab:prior_art} positions the proposed domain skill against neutral exchange schemas, co-simulation standards, single-solver LLM multibody studies, and modular CAE agent skills.

\input{tables/tab1_prior_art}

\subsection{Language-model multibody modelling and CAE agent skills}

Gerstmayr, Manzl, and Pieber~\cite{Gerstmayr2024LLM} initiated systematic evaluation of LLM-synthesized multibody scripts for Exudyn and SciPy in \emph{Multibody System Dynamics}, showing that direct code generation frequently hallucinates API arguments or misaligns joint frames with initial body poses. Subsequent single-solver studies have expanded along three complementary lines: execution-based self-validation and spatial-geometry benchmarking across rigid and flexible Exudyn models (\texttt{MecEng})~\cite{Moltner2026SelfValidation,Gerstmayr2026MecEng}, fine-tuned language models for PyChrono multiphysics code generation (\texttt{ChronoLLM})~\cite{Wang2026ChronoLLM}, and local retrieval-augmented generation (RAG) over internal manuals for closed-source particle simulation software (Pasimodo)~\cite{Baumann2026RAG}. In broader CAE, Shi and Zhang~\cite{Shi2026CAEHarness} showed that a general tool-using agent harness paired with curated documentation and execution feedback can match or surpass elaborate multi-agent pipelines, while Chandrasekhar et~al.~\cite{Chandrasekhar2026MESkills} packaged modular mechanical-engineering skills coupling LLMs with deterministic CAD, CFD, FEM, and linkage-synthesis scripts.

Moving from single-solver code generation to \emph{cross-solver multibody file conversion and verification} introduces a distinct semantic challenge: an agent translating one mechanism across the in-house DAE solver, Adams, MuJoCo, Simscape, and Exudyn must reconcile incompatible coordinate charts, inertia conventions, and constraint approximations. In particular, Gerstmayr et~al.~\cite{Gerstmayr2026MecEng} evaluated single-shot generation across rigid and flexible Exudyn tasks (\texttt{MecEng}) and identified closed-loop agentic verification workflows with automated geometric and physical checks as a key next step. The proposed skill directly implements such a closed-loop workflow across five heterogeneous rigid-body solvers. Unlike prior single-solver and generic CAE agent approaches~\cite{Gerstmayr2024LLM,Moltner2026SelfValidation,Gerstmayr2026MecEng,Wang2026ChronoLLM,Baumann2026RAG,Shi2026CAEHarness,Chandrasekhar2026MESkills}, it shifts the agent's primary output from solver-native scripts to a closure-checked canonical IR backed by a queryable catalogue, explicit realization contracts, and $SO(3)$ pose cross-verification.

\subsection{Neutral multibody schemas and cross-solver formulations}

Earlier neutral multibody schemas---MechXML~\cite{Vidal2005MechXML}, MbsML/MbsLab~\cite{Gonzalez2006Benchmarking,Gonzalez2007Interoperability}, and ontology or SysML representations~\cite{KortelainenMikkola2010,KortelainenMikkola2013}---cleanly separated rigid bodies, frames, joints, and force elements, yet lacked machine-checkable realization contracts, explicit refusal boundaries, and agent-facing lookup procedures. Acausal languages such as Modelica MultiBody~\cite{Otter2003Modelica} operate within a single equational compiler family, whereas the Functional Mock-up Interface (FMI~2.0/3.0)~\cite{Blochwitz2012FMI,Junghanns2021FMI3} and System Structure and Parameterization (SSP)~\cite{SSP2019Standard} couple compiled black-box Functional Mock-up Units (FMUs) at the port level rather than translating solver-native mechanical topology. Pairwise importers such as Chrono's Adams parser~\cite{Tasora2016Chrono} likewise bridge one dialect without contract typing. Because maximal-coordinate DAE engines~\cite{Orlandea1977Adams,Petzold1982,Gear1985SI2,ChungHulbert1993,ArnoldBruls2007,GarciaDeJalon2013Redundant}, recursive $O(n)$ minimal-coordinate engines~\cite{Featherstone2008,Todorov2014Convex,Baumgarte1972}, and symbolic reduction environments~\cite{Pantelides1988,ShampineReichelt1997} employ distinct mathematical formulations for the same mechanism, explicit contract typing and archival reference suites~\cite{HairerWanner1996,Andrews1971,Masoudi2013IFToMM,IFToMMBenchmarkPortal,Bricard1897} are essential for reliable cross-solver conversion.

\section{Architecture of the Cross-Solver Multibody Skill}
\label{sec:skill}

To let a language-model agent translate and verify multibody models without guessing solver syntax, the \texttt{multibody-backends} skill exposes solver capabilities, convention transforms, realization contracts, and pose verification as deterministic command-line operators inside a standard tool-use loop (Fig.~\ref{fig:arch}).

\subsection{Agent workflow and canonical rigid-body representation}
\label{sec:ir_semantics}

On any modelling or conversion prompt, the agent follows the four-stage loop in Fig.~\ref{fig:arch}: querying the semantic catalogue (\texttt{S1}), authoring a canonical \texttt{mbd.text/1} JSON model until initial kinematic closure passes (\texttt{S2}), invoking typed forward projectors with contract recording or explicit refusals (\texttt{S3}), and cross-verifying COM positions and $SO(3)$ orientations across distinct solver formulations (\texttt{S4}).

The canonical IR \texttt{mbd.text/1} defines a rigid-body mechanism in SI units relative to a reference Index-3 DAE~\cite{Shabana2020,Bauchau2011}. Let $\widehat{\cdot}:\mathbb{R}^3\to\mathfrak{so}(3)$ denote the skew-symmetric cross-product map ($\widehat{\mathbf{a}}\mathbf{b} = \mathbf{a}\times\mathbf{b}$) with inverse $(\cdot)^\vee:\mathfrak{so}(3)\to\mathbb{R}^3$. Each rigid body $i \in \{1,\dots,n_b\}$ carries mass $m_i > 0$ (or $m_i = 0$ only when full translational degrees of freedom are constrained under Eq.~\eqref{eq:ker_posdef}), body-frame COM offset $\mathbf{c}_i \in \mathbb{R}^3$, and symmetric positive-semidefinite COM inertia tensor $\mathbf{J}_i \in \mathbb{R}^{3\times 3}$ following the standard physics sign convention $(\mathbf{J}_i)_{\alpha\beta} = -\int\rho x_\alpha x_\beta\,\mathrm{d}V$ for $\alpha\neq\beta$. At $t=0$, its geometric frame pose $(\mathbf{p}_i(0), \mathbf{R}_i(0)) \in \mathbb{R}^3 \times SO(3)$ defines the world COM position $\mathbf{r}_i = \mathbf{p}_i + \mathbf{R}_i\mathbf{c}_i$, paired with initial spatial COM velocity $(\dot{\mathbf{r}}_i(0), \boldsymbol{\omega}_i(0))$ and body-frame angular velocity $\boldsymbol{\omega}_i^b = \mathbf{R}_i^\top\boldsymbol{\omega}_i$. Stacking COM positions and initially normalized Euler parameters ($\|\mathbf{e}_i(0)\|_2 = 1$) into $\mathbf{q} \in \mathbb{R}^{7n_b}$ with tangent kinematics $\dot{\mathbf{q}} = \mathbf{G}(\mathbf{q})\mathbf{v}$ preserves unit-quaternion invariants on $S^3$ without entering the constraint vector $\mathbf{\Phi}$. Collecting mixed-frame velocities $\mathbf{v}_i = [\dot{\mathbf{r}}_i^\top, (\boldsymbol{\omega}_i^b)^\top]^\top$ into $\mathbf{v} \in \mathbb{R}^{6n_b}$ and defining the tangent-space constraint Jacobian $\mathbf{A}(\mathbf{q},t) = \mathbf{\Phi}_q(\mathbf{q},t)\mathbf{G}(\mathbf{q}) \in \mathbb{R}^{n_c \times 6n_b}$, the canonical equations of motion read
\begin{align}
  \mathbf{M}\dot{\mathbf{v}} + \mathbf{A}(\mathbf{q},t)^\top \boldsymbol{\lambda} &= \mathbf{Q}_a(\mathbf{q},\mathbf{v},t) - \mathbf{Q}_v(\mathbf{v}), \label{eq:eom_dyn} \\
  \mathbf{\Phi}(\mathbf{q},t) &= \mathbf{0} \in \mathbb{R}^{n_c}, \label{eq:eom_con}
\end{align}
where $\mathbf{M} = \mathrm{blockdiag}(m_i\mathbf{I}_3, \mathbf{J}_i)$, $\mathbf{Q}_v$ stacks $(\mathbf{0},\,\widehat{\boldsymbol{\omega}}_i^b\mathbf{J}_i\boldsymbol{\omega}_i^b)$, $\mathbf{Q}_a$ collects world-frame net forces and body-frame COM torques (gravity, springs, unilateral stops, 6-DOF bushings, and expression loads), $\mathbf{\Phi}(\mathbf{q},t)$ collects ideal joints and prescribed motions, and $\boldsymbol{\lambda} \in \mathbb{R}^{n_c}$ are Lagrange constraint multipliers.

Before generating any native input file, the pre-solve admissibility check validates JSON schema, SI units, and initial kinematic closure separately on translational constraint rows $\mathbf{\Phi}_{\text{pos}}$ (m, formulated as smooth Cartesian anchor offsets $\mathbf{x}_1-\mathbf{x}_2=\mathbf{0}$ for coincident joints and Euclidean gaps $\|\mathbf{x}_1-\mathbf{x}_2\|_2 - d = 0$ for non-zero distance constraints $d>0$) and joint-axis angular misalignment rows $\mathbf{\Phi}_{\text{rot}}$ (rad, converting axis dot-product residuals to small-angle deviations via $\arcsin$ or $\arccos$):
\begin{equation}
  \begin{aligned}
    \|\mathbf{\Phi}_{\text{pos}}(\mathbf{q}_0, 0)\|_\infty &\le \varepsilon_{\text{pos}} L_0, &
    \|\mathbf{\Phi}_{\text{rot}}(\mathbf{q}_0, 0)\|_\infty &\le \varepsilon_{\text{rot}}, \\
    \|(\mathbf{A}\mathbf{v}_0 + \mathbf{\Phi}_t)_{\text{pos}}\|_\infty &\le \varepsilon_{\text{vel}} V_0, &
    \|(\mathbf{A}\mathbf{v}_0 + \mathbf{\Phi}_t)_{\text{rot}}\|_\infty &\le \varepsilon_{\omega},
  \end{aligned}
  \label{eq:ic_gate}
\end{equation}
with unit-floored scales $L_0 = \max(1\text{ m},\, \max_i \|\mathbf{r}_i(0)\|_2)$ and $V_0 = \max(1\text{ m/s},\, \max_i \|\dot{\mathbf{r}}_i(0)\|_2)$ (anchored to the world origin; for mechanisms displaced far from the origin, recentering coordinates or replacing $L_0$ with the relative inter-body span preserves translation invariance), $\varepsilon_{\text{pos}} = \varepsilon_{\text{vel}} = 10^{-6}$, $\varepsilon_{\text{rot}} = 10^{-6}\text{ rad}$, and $\varepsilon_{\omega} = 10^{-6}\text{ rad/s}$. Any model violating Eq.~\eqref{eq:ic_gate} is rejected before projection with per-joint residual diagnostics returned to the agent. On a smooth manifold of constant constraint rank $r$ with consistent acceleration constraints ($\boldsymbol{\gamma} \in \mathrm{range}(\mathbf{A})$), Eqs.~\eqref{eq:eom_dyn}--\eqref{eq:eom_con} yield a unique acceleration $\dot{\mathbf{v}}$ even for point-mass links ($\mathbf{J}_i = \mathbf{0}$) or overconstrained loops ($n_{\text{red}} = n_c - r > 0$) whenever~\cite{GarciaDeJalon2013Redundant}
\begin{equation}
  \mathbf{w}^\top \mathbf{M} \mathbf{w} > 0 \qquad \forall\,\mathbf{w} \in \ker\mathbf{A}(\mathbf{q},t) \setminus \{\mathbf{0}\}.
  \label{eq:ker_posdef}
\end{equation}

\subsection{Read-only semantic union catalogue and conversion scope}
\label{sec:catalogue}

\begin{figure}[t]
  \centering
  \includegraphics{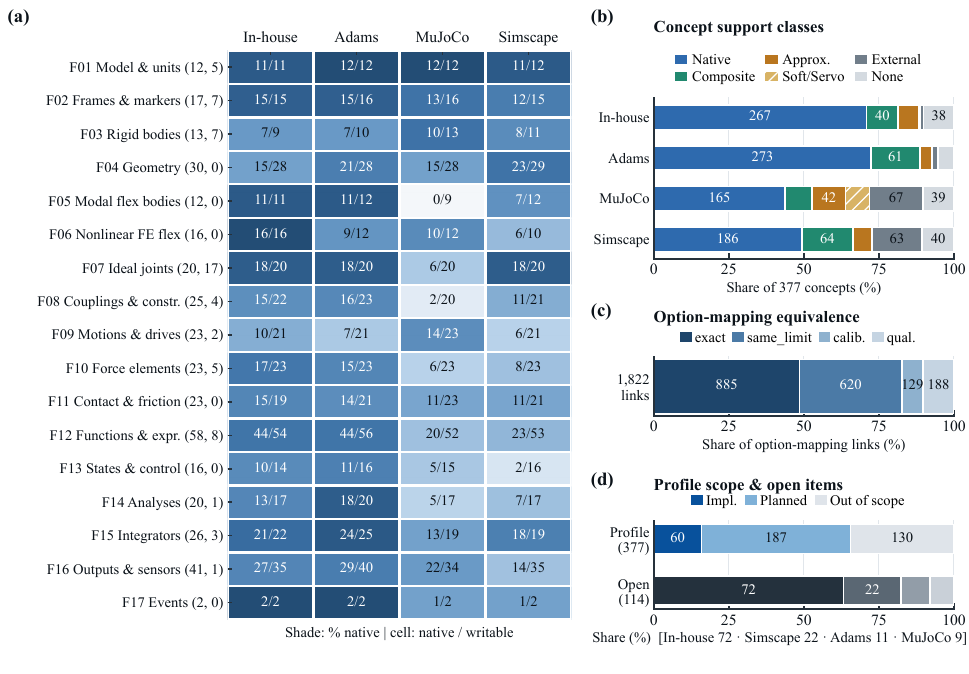}
  \caption{Read-only cross-solver semantic union catalogue across the four indexed backends (377 concepts in 17 families). (a)~Per-family native share (\texttt{native}/\texttt{total}); cell labels give \texttt{native}/\texttt{writable} ($\texttt{writable} = \texttt{total} - \texttt{None}$) and row parentheses list (catalogued, executable \texttt{mbd.text/1}) concepts. (b)~Catalogue support classes across 377 concepts, corresponding one-to-one with the six runtime contract classes in Section~\ref{sec:projectors} (\texttt{Approx.} $\leftrightarrow$ \texttt{first\_order}, \texttt{External} $\leftrightarrow$ \texttt{callback}). (c)~Equivalence-tier distribution across 1,822 directed option-mapping links. (d)~Executable profile scope (60 implemented, 187 planned, 130 out of scope) and 114 isolated open option--target records.}
  \label{fig:catalog}
\end{figure}

Because vendor manuals scatter equivalent modelling concepts across incompatible keyword hierarchies, the skill queries a read-only semantic union catalogue covering four indexed backends across 17 domain families (Table~\ref{tab:backends} and Fig.~\ref{fig:catalog}). The catalogue indexes 377 concepts, 1,033 parametric options, 1,565 structural relations, and 1,822 directed option-mapping links stratified into four equivalence tiers: \texttt{exact} (48.6\%), \texttt{same\_limit} (34.0\%, converging asymptotically as penalty scale $\tau\to 0$ or servo gain $k_p\to\infty$), \texttt{calibrated} (7.1\%, valid within a bounded operating envelope), and \texttt{qualitative} (10.3\%, barred from automated translation). Where vendor manuals leave an option's semantics incomplete, 114 unresolved option--target records are isolated as open records rather than guessed (Fig.~\ref{fig:catalog}(d)). Every catalogue entry and mapping tier was curated directly against solver documentation and verified against executable test cases before being frozen as read-only reference data. Notably, 72 of the 114 open records (63.2\%) belong to the proprietary in-house DAE solver (compared with 22 in Simscape, 11 in Adams, and 9 in MuJoCo): whereas mature public commercial and open-source manuals document option interactions extensively, legacy internal documentation leaves several optional keyword combinations under-specified. Explicitly isolating these 72 records prevents an agent from extrapolating undocumented proprietary options while demonstrating that open-record quarantine is particularly valuable when integrating closed-source industrial codes. Of the 377 catalogued concepts---which also index flexible bodies and contact---60 rigid-body concepts are implemented in the executable \texttt{mbd.text/1} profile, while 187 are planned and 130 lie outside the profile's scope. Separating lookup coverage from executable projection ensures that every automated conversion relies strictly on verified transforms.

\input{tables/tab2_backends}

\subsection{Typed forward projection, realization contracts, and $SO(3)$ verification}
\label{sec:projectors}

For each admissible model passing Eq.~\eqref{eq:ic_gate}, forward projector $\mathcal{P}_k$ ($k \in \{1,\dots,5\}$) either generates native solver inputs together with an element-level realization contract record or aborts with \texttt{not\_convertible} naming the unsupported construct. As detailed in Table~\ref{tab:backends}, refusals distinguish solver mathematical limits (\textbf{[S]}, such as $I=0$ in MuJoCo or fixed-step explicit Runge--Kutta in variable-order DAE engines) from features outside a projector's current scope (\textbf{[P]}, such as universal joints in the lightweight Exudyn projector).

Across the five backends summarized in Table~\ref{tab:backends}~\cite{AdamsSolverManual,Todorov2014Convex,MuJoCoDoc,SimscapeMultibodyManual,ShampineReichelt1997,Gerstmayr2024Exudyn,ChungHulbert1993,ArnoldBruls2007}, the projectors automate eight convention transforms: inertia-tensor sign and ordering, orientation charts, algebraic versus spanning-tree loop closure, initial speed-drive phase binding (\texttt{ICDISP} in Adams), unilateral compression-only couplers, world- versus body-fixed load frames and callbacks, solver-setting precedence, and unified SI COM output extraction. In particular, inertia tensors ($I_{\alpha\beta}\equiv(\mathbf{J}_i)_{\alpha\beta}$) require backend-specific layouts: Adams negates off-diagonal terms in \texttt{IP} order $(I_{xx},I_{yy},I_{zz},-I_{xy},-I_{zx},-I_{yz})$; the in-house body record orders $(I_{11}, I_{22}, I_{33}, I_{12}, I_{23}, I_{13})$; MuJoCo diagonalizes $\mathbf{J}_i$ into positive principal inertias and a principal-axis quaternion; Simscape splits $[I_{xx},I_{yy},I_{zz}]$ and $[I_{yz},I_{xz},I_{xy}]$ with the sign of $\mathbf{J}_i$; and Exudyn uses $[I_{xx},I_{yy},I_{zz},I_{yz},I_{xz},I_{xy}]$. Orientation charts likewise map canonical rotation matrices to $Z$--$X$--$Z$ (rad) Euler angles in Adams and the in-house solver, quaternions in MuJoCo, rotation matrices in Simscape, and Euler parameters in Exudyn. For recursive minimal-coordinate projection to MuJoCo, the projector constructs a deterministic breadth-first spanning tree rooted at ground over kinematic joints, emits native tree joints along spanning edges, and lowers every remaining chord joint into paired \texttt{connect} equality constraints tagged with a \texttt{soft} contract; algebraic state expressions are parsed into a typed syntax tree and lowered to native Adams \texttt{FUNCTION} expressions, Simscape sensor-driven force subnetworks, or stage-synchronous \texttt{mjcb\_passive} / Exudyn callbacks.

Each translated element receives one of six runtime realization contracts matching the support classes in Fig.~\ref{fig:catalog}(b). Three classes preserve Eqs.~\eqref{eq:eom_dyn}--\eqref{eq:eom_con} exactly: \texttt{exact} (native primitive), \texttt{composite} (finite native assembly), and \texttt{callback} (stage-synchronous runtime force evaluation). Three classes flag explicit mathematical approximations: \texttt{soft} (penalty loop closure with time scale $\tau=\texttt{solref[0]}$ and impedance $d\in(0,1)$~\cite{Todorov2014Convex,MuJoCoDoc}, approaching exact closure as $\tau\to 0$ under $\Delta t\le\tau/2$), \texttt{servo} (high-gain prescribed actuation approaching exact motion as $k_p\to\infty$), and \texttt{first\_order} (canonical small-angle linear 6-DOF bushing stiffness/damping $\boldsymbol{\tau} \approx -\mathbf{K}_\theta\boldsymbol{\theta} - \mathbf{C}_\theta\dot{\boldsymbol{\theta}}$ near $\boldsymbol{\theta}=\mathbf{0}$, realized by sequential-hinge or Euler-angle approximations tagged in MuJoCo and Exudyn and by native Cardan-angle elements in Adams, Simscape, and the in-house solver, so all five realizations agree to first order at $\boldsymbol{\theta}=\mathbf{0}$; Table~\ref{tab:pitfalls} separately reports the $0.46$~mrad BCH bound against an isotropic $SO(3)$ geodesic law $\mathbf{K}_\theta\log(\mathbf{R}_{\text{rel}})^\vee$ and the $0.37$~mrad crane parity against Adams' Cardan element). To make the canonical representation and contract records concrete, the following excerpt contrasts two representative \texttt{mbd.text/1} elements---a unilateral compression-only bumper and the Bricard loop-closing revolute joint \texttt{joint\_P5}---with the contract records returned by the MuJoCo and Simscape projectors:
\begin{quote}
\vspace{-2pt}
\hrule\vspace{3pt}
\noindent\begin{minipage}[t]{0.48\linewidth}
\raggedright\scriptsize\ttfamily
\textbf{\textrm{Canonical \texttt{mbd.text/1} elements (input)}}\\
\{"id":"sd\_bumper", "kind":"spring\_damper",\\
\phantom{\{} "frame\_i":"f\_slider", "frame\_j":"f\_ground",\\
\phantom{\{} "stiffness":80, "damping":2,\\
\phantom{\{} "free\_length":1, "branch":"compression\_only"\}\\
\{"id":"joint\_P5", "kind":"ideal\_joint",\\
\phantom{\{} "joint\_type":"revolute",\\
\phantom{\{} "frame\_i":"ground\_P5", "frame\_j":"link5\_P5"\}
\end{minipage}\hfill
\begin{minipage}[t]{0.49\linewidth}
\raggedright\scriptsize\ttfamily
\textbf{\textrm{Emitted realization contract records (output)}}\\
MuJoCo: \{"id":"sd\_bumper", "class":"exact",\\
\phantom{MuJoCo: } "target":"spatial tendon dead-band"\}\\
Simscape: \{"id":"sd\_bumper",\\
\phantom{Simscape: } "class":"composite",\\
\phantom{Simscape: } "target":"Sensor+Fcn+InternalForce"\}\\
MuJoCo: \{"id":"joint\_P5", "role":"closure",\\
\phantom{MuJoCo: } "class":"soft", "target":"2x connect"\}\\
Simscape: \{"id":"joint\_P5", "class":"exact"\}
\end{minipage}
\vspace{3pt}\hrule
\vspace{-2pt}
\end{quote}
Projecting the same canonical element thus yields backend-specific contracts (\texttt{exact} vs.\ \texttt{composite} or \texttt{soft}) that remain machine-readable in \texttt{S4}, whereas projecting an unsupported construct such as $I=0$ to MuJoCo terminates immediately with a \texttt{not\_convertible} refusal.

To compare converted solutions in \texttt{S4}, solver outputs are mapped to world-frame COM trajectories $(\mathbf{r}_i(t), \mathbf{R}_i(t))$ on a common uniform grid $\mathcal{T} \subset [0,T]$. Because adaptive DAE and fixed-step solvers sample different discrete times, COM positions use $C^1$ cubic Hermite splines and orientations use $C^1$, $O(\Delta^4)$ left-multiplied spatial cubic Hermite interpolation~\cite{KimKimShin1995,ParkRavani1997,BrulsCardonaArnold2012} on $[t_k, t_{k+1}]$ ($\Delta = t_{k+1}-t_k$, $s=(t-t_k)/\Delta$) from world-frame angular velocities $\boldsymbol{\omega}_k, \boldsymbol{\omega}_{k+1}$:
\begin{equation}
  \mathbf{R}(t) = \exp\!\big(\widehat{\boldsymbol{\phi}(s)}\big)\mathbf{R}_k, \qquad
  \boldsymbol{\phi}(s) = h_{10}(s)\Delta\boldsymbol{\omega}_k + h_{01}(s)\boldsymbol{\theta}_{k+1} + h_{11}(s)\Delta\mathbf{J}_l^{-1}(\boldsymbol{\theta}_{k+1})\boldsymbol{\omega}_{k+1},
  \label{eq:so3_hermite}
\end{equation}
with $h_{10}(s) = s^3-2s^2+s$, $h_{01}(s) = 3s^2-2s^3$, $h_{11}(s) = s^3-s^2$, relative rotation vector $\boldsymbol{\theta}_{k+1} = \log(\mathbf{R}_{k+1}\mathbf{R}_k^\top)^\vee$ ($\alpha = \|\boldsymbol{\theta}_{k+1}\|_2 < \pi$, requiring output sampling finer than half a revolution per step on high-speed rotors to avoid $2\pi$ aliasing), and inverse left Jacobian $\mathbf{J}_l^{-1}(\boldsymbol{\theta}) = \mathbf{I} - \frac{1}{2}\widehat{\boldsymbol{\theta}} + \frac{1 - (\alpha/2)\cot(\alpha/2)}{\alpha^2}\widehat{\boldsymbol{\theta}}^2$ (switching to its $1/12 + \alpha^2/720$ Taylor series for $\alpha < 10^{-4}$~rad). Compared with $C^0$, $O(\Delta^2)$ SLERP~\cite{Shoemake1985SLERP}, the fourth-order Hermite scheme~\eqref{eq:so3_hermite} keeps resampling error well below solver discretization error. Pointwise orientation discrepancy is measured by the numerically stable \texttt{atan2} geodesic angle~\cite{Huynh2009Rotations},
\begin{equation}
  d_{SO(3)}(\mathbf{R}_1, \mathbf{R}_2) = \operatorname{atan2}\!\Big(\tfrac{1}{2}\|(\mathbf{R}_1^\top\mathbf{R}_2 - \mathbf{R}_2^\top\mathbf{R}_1)^\vee\|_2,\;\tfrac{1}{2}(\mathrm{tr}(\mathbf{R}_1^\top\mathbf{R}_2)-1)\Big).
  \label{eq:geodesic}
\end{equation}
Worst-case trajectory discrepancies across all moving bodies and grid points via Eqs.~\eqref{eq:so3_hermite}--\eqref{eq:geodesic},
$e_{\text{pos}} = \max_{i,\,t\in\mathcal{T}}\|\mathbf{r}_i^{(1)}(t)-\mathbf{r}_i^{(2)}(t)\|_2$ and
$e_{\text{rot}} = \max_{i,\,t\in\mathcal{T}} d_{SO(3)}(\mathbf{R}_i^{(1)}(t),\mathbf{R}_i^{(2)}(t))$,
are normalized against fixed engineering tolerances $L_{\text{ref}} = 10^{-4}\text{ m}$ and $\Theta_{\text{ref}} = 10^{-3}\text{ rad}$ via utilization $u = \max(e_{\text{pos}}/L_{\text{ref}},\, e_{\text{rot}}/\Theta_{\text{ref}})$, where $u \le 1$ defines a pass. Unlike the scale-normalized initial closure check in Eq.~\eqref{eq:ic_gate}, these fixed absolute thresholds target the $0.1$--$10$~m engineering-mechanism scale studied here (for sub-millimetre micro-mechanisms or multi-decametre structures, $L_{\text{ref}}$ should be rescaled to the characteristic length).

\section{Verification of the Underlying Conversion Layer}
\label{sec:verifier_val}

Before evaluating language-model agents, the deterministic conversion and verification layer is verified independently so that agent errors in Section~\ref{sec:llm} can be attributed unambiguously to language-model reasoning rather than translator defects.

\subsection{Cross-solver parity across elementary laws, assemblies, and IFToMM benchmarks}

\begin{figure}[!htbp]
  \centering
  \includegraphics[width=0.90\linewidth]{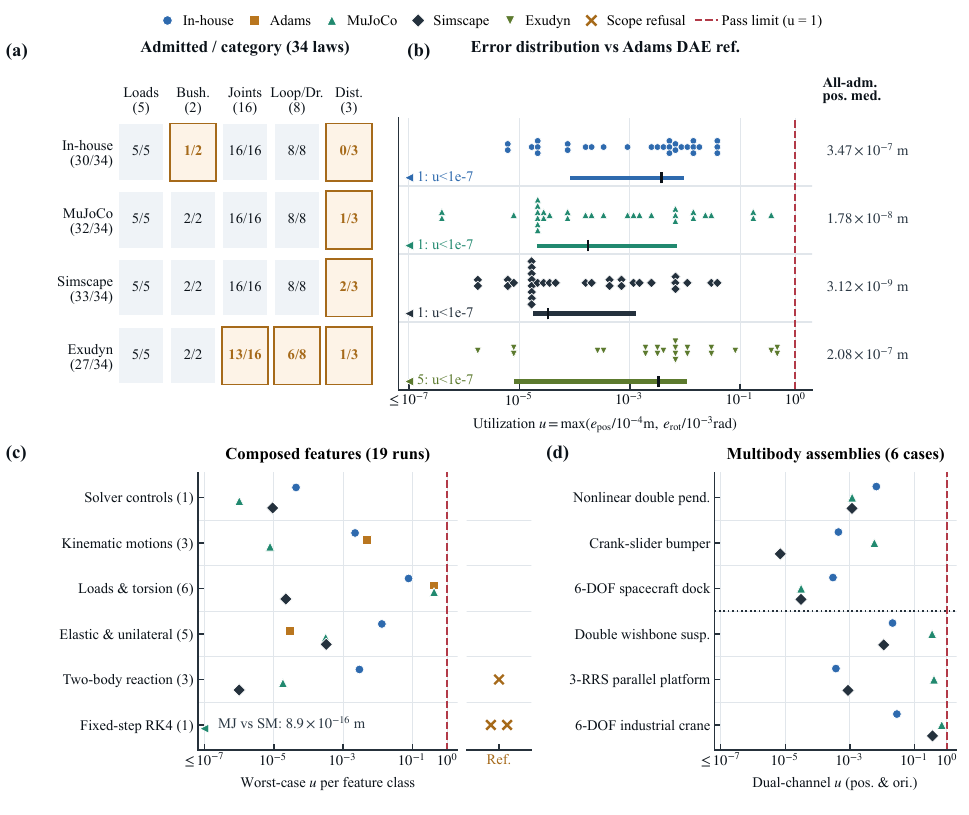}
  \caption{Verification of deterministic forward conversion across 34 elementary laws (five projectors), 19 composed feature runs, and six multibody assemblies (four catalogued projectors) under utilization $u = \max(e_{\text{pos}}/10^{-4}\text{ m},\, e_{\text{rot}}/10^{-3}\text{ rad})$ ($u \le 1$ pass). Every admitted run across all panels passes; amber tiles and \texttt{Ref.} crosses mark intentional \texttt{not\_convertible} scope boundaries (\textbf{[S]}/\textbf{[P]} in Table~\ref{tab:backends}), not solver failures. (a)~Admissibility matrix across five physical categories (\texttt{Loop/Dr.} = loops, initial velocities, and drives). (b)~Wilkinson dot strips vs.\ Adams showing interquartile range bars, median ticks, floor counts ($u < 10^{-7}$), and all-admissible position medians. (c)~Worst-case $u$ across 19 composed runs (10 Adams-referenced and 9 Simscape-referenced runs). (d)~Six multibody assemblies vs.\ Adams (dotted line separates three 2--3-body mechanisms from three 6--8-body multi-loop assemblies; all 18 comparisons satisfy $u \le 1$, with MuJoCo crane at $\Delta t = 20\,\mu$s).}
  \label{fig:ladder}
\end{figure}

Figure~\ref{fig:ladder} verifies deterministic projection from one canonical \texttt{mbd.text/1} file per mechanism across 34 elementary laws, 19 composed feature runs, and six multibody assemblies. On the 34 elementary laws (Fig.~\ref{fig:ladder}(a)--(b)), pairs where both solvers hold an \texttt{exact} contract achieve sub-micrometre median COM position parity relative to Adams: $1.51\times 10^{-7}$~m for the in-house DAE solver ($n=22$), $2.08\times 10^{-9}$~m for MuJoCo ($n=9$), and $1.87\times 10^{-9}$~m for Simscape ($n=21$), tightening the all-admissible medians shown in Fig.~\ref{fig:ladder}(b). Unsupported constructs trigger explicit \texttt{not\_convertible} refusals before solving: four laws produce seven refusals across the three non-Adams catalogued projectors, while Exudyn~1.14.6 refuses five dot-product joint cases (universal, Hooke, and perpendicular joints) and two point--line/plane distance laws. Across the remaining \textbf{27 admissible laws}, Exudyn passes \textbf{27/27 against Adams} (median $2.08\times 10^{-7}$~m) and also intercepts auxiliary negative boundary checks on \texttt{prescribed\_motion}, \texttt{reaction\_body}, and a hinge closure violation.

Because all 27 Exudyn-admissible laws are also admissible in MuJoCo, cross-checking Exudyn directly against MuJoCo establishes a licence-free Python verification path. At MuJoCo's default coarse step ($\Delta t = 10^{-4}$~s, $\tau = 2\times 10^{-4}$~s), this open-source pair passes 26/27 laws (median $7.81\times 10^{-8}$~m across the 26 passing laws; $9.85\times 10^{-8}$~m across all 27 admissible laws), with the planar four-bar loop at $1.27\times 10^{-3}$~rad due to \texttt{soft} cut-joint compliance; tightening MuJoCo to $\Delta t = 2\times 10^{-5}$~s ($\tau = 4\times 10^{-5}$~s) reduces the planar four-bar gap to $2.13\times 10^{-6}$~m and $4.03\times 10^{-5}$~rad, bringing the licence-free Exudyn--MuJoCo path to \textbf{27/27} (median $9.85\times 10^{-8}$~m, max $4.75\times 10^{-5}$~m / $3.47\times 10^{-4}$~rad).

The 19 composed runs (17 distinct mechanisms plus two pre-Stage-5 Simscape snapshots) combine multiple features---applied loads, state expressions, multi-body coupling, and explicit fixed-step integration---across the four catalogued backends (Fig.~\ref{fig:ladder}(c)). All 16 admissible cases agree within $4.2\times 10^{-5}$~m, while three runs log four expected refusals: one \texttt{explicit\_rk\_fixed} case refused by both DAE engines (agreeing to $8.9\times 10^{-16}$~m between MuJoCo \texttt{RK4} and Simscape \texttt{ode4}) and two \texttt{reaction\_body} cases refused by Simscape. Across all six multibody assemblies spanning 2 to 8 bodies (Fig.~\ref{fig:ladder}(d)), \textbf{all 18 cross-solver comparisons against Adams pass both position and orientation tolerances}.

\input{tables/tab5_iftomm}

To anchor the converter against external community references, Table~\ref{tab:iftomm} projects seven IFToMM benchmarks~\cite{Masoudi2013IFToMM,IFToMMBenchmarkPortal} across all five solvers from one canonical file per mechanism. Every admissible run satisfies the official IFToMM criterion across all five backends. On the planar pendulum, the four DAE and symbolic backends admit point-mass $I=0$ via Eq.~\eqref{eq:ker_posdef}, whereas MuJoCo refuses $I=0$ and matches to sub-microradian accuracy under minimal regularization ($I=10^{-8}\text{ kg\,m}^2$). On the four-bar equilibrium linearization, all five solvers match the archival damped pole $\boldsymbol{\mu}_{121}$ under the unified conjugate-pair 2-norm within $1.4\times 10^{-8}$--$4.4\times 10^{-6}$~s$^{-1}$, with zero spurious modes in the in-house DAE solver ($4.1\times 10^{-7}$~s$^{-1}$), Simscape ($6.2\times 10^{-8}$~s$^{-1}$), Adams, and Exudyn. On smooth closed loops---including the overconstrained spatial 6R Bricard linkage~\cite{Bricard1897} ($n_{\text{red}}=1$, $\mathrm{rank}(\mathbf{A})=29/30$)---all five solvers pass under default automatic projection or catalogue-advised rules (\textbf{[D]}/\textbf{[C]} in Appendix Table~\ref{tab:solver_settings}), stay orders of magnitude below official energy limits, agree pairwise within micrometres, and sit at the $0.35$~mm lower bound of published IFToMM scatter. By contrast, on the collinear-singularity double and 55-body multiple four-bar mechanisms~\cite{Gonzalez2016Singular}, default DAE settings initially fail or time out at rank-deficient crossings, whereas per-case configuration via the solver-option layer (\textbf{[T]} in Table~\ref{tab:solver_settings}) enables all five solvers to complete the full $10$~s trajectory within official energy criteria ($|\Delta E|<0.1$~J and $<1.0$~J).

\subsection{Why deterministic contracts and solver-option rules matter for agents}

Validating the conversion layer also explains why an LLM agent should author canonical models under explicit contract and solver-option rules rather than writing solver files directly. Pre-solve closure (Eq.~\eqref{eq:ic_gate}) intercepts seeded $10^{-5}$-scale initial-state errors before any native input is written, preventing downstream integrators from absorbing assembly inconsistencies into transient drift. Table~\ref{tab:pitfalls} summarizes seven further physical and numerical pitfalls uncovered across the five backends together with the deterministic rules encoded into the skill and realization contracts.

\input{tables/tab3_pitfalls}

Each entry in Table~\ref{tab:pitfalls} illustrates a failure mode that passes native syntax checks cleanly while corrupting dynamics unless the agent knows the backend's formulation boundary. Flipping the sign of a single off-diagonal inertia term $I_{xy}$ on an asymmetric 3D pendulum amplifies trajectory error by five orders of magnitude without raising a parser error, motivating automated per-backend inertia layout in \texttt{S3}. Similarly, MuJoCo's implicit integrators mask cross-branch velocity derivatives of passive spring--damper elements on the stiff flyball governor, whereas explicit \texttt{RK4} restores $1.24\times 10^{-6}$ RMS agreement; tightening MuJoCo's \texttt{soft} cut-joint scale $\tau$ on Andrews' squeezer~\cite{Andrews1971,HairerWanner1996} verifies $O(\tau^2)$ convergence to $5.87\times 10^{-7}$~J ($22.3$~nm vs.\ Simscape); and on the suspension's non-smooth $C^0$ bumpstop, tight-tolerance Index-3 \texttt{GSTIFF/I3} error estimators diverge by $148.9$~mm whereas stabilized Index-2 (\texttt{SI2}) or \texttt{HHT}~\cite{Gear1985SI2,Petzold1982,Negrut2007HHT} recover $0.40$--$0.46\,\mu$m parity (and \texttt{GSTIFF/SI2} likewise tightens Adams double four-bar \texttt{ref.\,79} agreement from $4.94$~mm under \texttt{HHT/I3} to $0.56$~mm). Encoding these diagnostic rules directly into the read-only catalogue and realization contracts separates backend numerical characteristics from genuine modelling errors when an LLM agent diagnoses \texttt{S4} parity verdicts.

\section{Language-Model Agent Evaluation}
\label{sec:llm}

With the deterministic conversion layer verified across all five backends, we now address the central focus of this article: evaluating how frontier and open-weight language-model agents perform cross-solver multibody lookup, authoring, translation, and verification when equipped with the \texttt{multibody-backends} skill, and diagnosing where multi-step agent workflows succeed or fail.

\subsection{Evaluation suite, arm visibility, automated checks, and skill routing}

\begin{figure}[!htbp]
  \centering
  \includegraphics{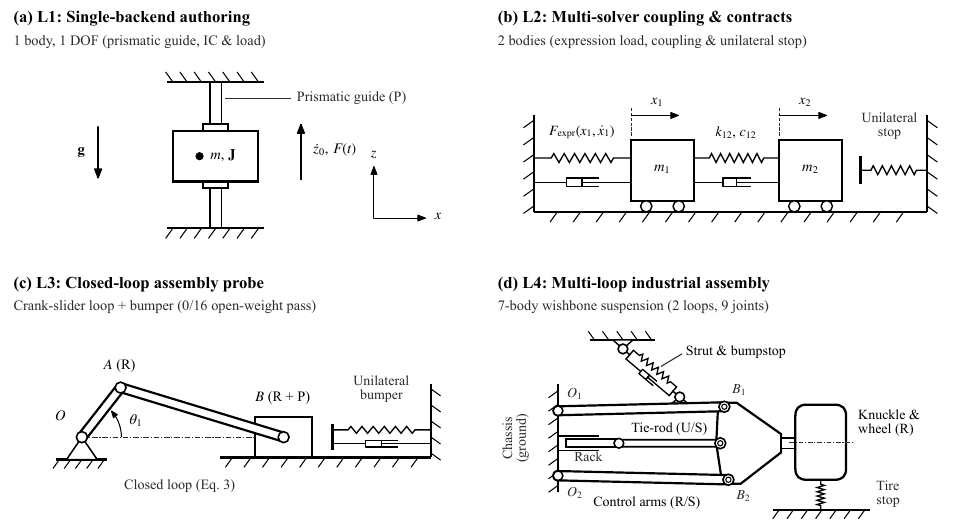}
  \caption{Representative mechanisms spanning the progressive \texttt{L1}--\texttt{L4} language-model agent evaluation ladder (Table~\ref{tab:llm_protocol}). (a)~\texttt{L1}: single-body prismatic guide with gravity, initial velocity, and applied load. (b)~\texttt{L2}: coupled two-body translation with state-expression feedback and unilateral stop contracts. (c)~\texttt{L3}: closed-loop crank-slider with unilateral bumper, representing the spatial closed-loop task where 0/16 open-weight models pass. (d)~\texttt{L4}: seven-body double-wishbone steering suspension with two spatial loops, coilover strut, bumpstop, and tire stop solved end to end by \texttt{DeepSeek-Flash}.}
  \label{fig:llm_mech}
\end{figure}

Table~\ref{tab:llm_protocol} summarizes our multi-tier evaluation suite, which extends the single-solver benchmark of Gerstmayr, Manzl, and Pieber~\cite{Gerstmayr2024LLM} to cross-solver modelling and verification, and Fig.~\ref{fig:llm_mech} illustrates the escalating mechanical complexity from single-body \texttt{L1} tasks to multi-loop \texttt{L4} industrial assemblies. Agents run in a single-agent JSON tool-calling loop with shell and file-editing tools. The frontier reference (\texttt{DeepSeek-Flash}) runs via cloud API under provider-default decoding, whereas all 17 open-weight checkpoints---including the sparse MoE model \texttt{qwen4:35b-a3b} (35.0B MoE backbone plus $\approx 21.4$B per-layer N-gram embedding tables, 56.4B total, 3.0B active) and the 16-model sweep---run locally through Ollama's native \texttt{/api/chat} interface at temperature $0.6$ with \texttt{q8\_0} KV cache, automatic native reasoning mode on reasoning-capable families, and per-turn output caps (\texttt{num\_predict}) of 5,120 tokens (6,144 tokens on \texttt{L3} \texttt{+Skill}); full checkpoint specifications, manifest digests, and context limits are tabulated in Appendix~\ref{app:models} (Table~\ref{tab:models_appendix}). The full \texttt{L0}--\texttt{L2} suites for \texttt{DeepSeek-Flash} and \texttt{qwen4:35b-a3b} share 15 common scenarios plus two suite-specific tasks each.

\input{tables/tab4_llm_protocol}

We varied access to the catalogue, workflow instructions and documentation across four evaluation arms. The canonical CLI remained executable in all four.
\begin{itemize}
  \item \textbf{\texttt{+Skill} / \texttt{full}:} exposes the procedural \texttt{multibody-backends} skill, the 377-concept semantic catalogue, MBD documentation, and the canonical CLI;
  \item \textbf{\texttt{no\_catalog}:} hides the 377-concept catalogue files and denies catalogue lookup subcommands while keeping the skill, documentation, and projection/verification CLI intact;
  \item \textbf{\texttt{no\_skill}:} hides both the procedural skill and the catalogue files while retaining repository documentation and the CLI;
  \item \textbf{\texttt{Bare} (\texttt{no\_skill\_no\_docs}):} a CLI-only canonical-IR baseline that hides the skill, catalogue, MBD documentation, and backend source tree, leaving only the canonical CLI \texttt{--help} output and runtime error messages.
\end{itemize}
Because \texttt{Bare} is a CLI-only canonical-IR baseline rather than raw solver syntax generation from memory, strong tool-trained agents can still probe \texttt{--help} and validation messages iteratively (explaining why \texttt{Qwen3.8-27B} reaches $94\%$ on \texttt{L2} Bare in Fig.~\ref{fig:llm}(b), albeit without skill guidance).

All grading is automated without LLM-based judging and inspects three aspects: command execution (verifying that the agent called lookup, projection, or cross-verification subcommands rather than fabricating answers), canonical IR and contract artifacts, and numerical agreement with solver runs or analytical solutions. Strict task completion requires passing every check across all three aspects; runs that produce accurate physics can therefore still fail strict grading on a single command-format check, which we separate in Section~\ref{sec:failure_breakdown}. Because the \texttt{+Skill} arm adds one skill-load check per task absent in \texttt{Bare}, we distinguish \textbf{applicable checks} (all unwaived checks in a given arm) from symmetric \textbf{domain checks} (excluding the skill-load check from both arms: Common-36 across \texttt{L0}--\texttt{L2} and Common-49 across \texttt{L0}--\texttt{L3}). Component-removal ablations waive only the single check asserting invocation of the hidden resource. Each evaluation cell is a single run ($n=1$) and is interpreted diagnostically.

Before measuring modelling accuracy, we verified skill activation when co-installed alongside six sibling engineering skills covering single-solver modelling, flexible-body import, parametric mechanical-design specification, CAD assembly, results post-processing, and technical patent-ledger extraction. On the first routing test across 16 prompts, lexical routing reached $16/16$ whereas lightweight and full LLM routers misrouted one patent-classification prompt to the mechanical-design skill ($15/16$). Sharpening negative trigger boundaries in the skill metadata eliminated this false positive and achieved \textbf{18/18 trigger-routing accuracy} across all three router tiers on the expanded 18-prompt suite.

\subsection{Frontier capability ceiling and component-removal ablations}

\input{tables/tab7_llm_benchmark}

\begin{figure}[t]
  \centering
  \includegraphics[width=0.94\linewidth]{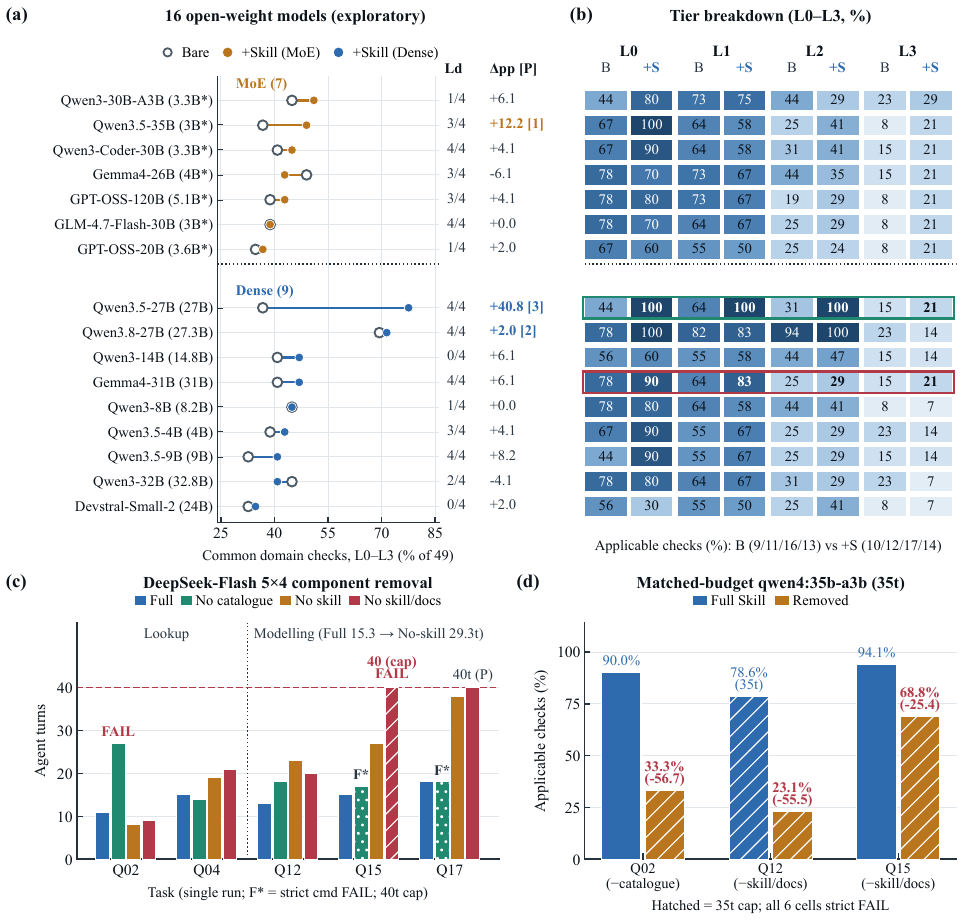}
  \caption{Language-model agent evaluation of the cross-solver multibody skill ($n=1$ per cell; diagonal hatching in (c)--(d) marks runs hitting the turn cap). (a)~Exploratory 16-model open-weight sweep across \texttt{L0}--\texttt{L3} grouped into MoE (7) and Dense (9) architectures (* denotes active parameters in billions), scored on the symmetric Common-49 domain denominator; labels show skill-load counts (\texttt{Ld}/4), percentage-point deltas, and full task passes \texttt{[P]}. (b)~Row-aligned per-tier applicable check rates (\texttt{B}: 9/11/16/13 vs.\ \texttt{+S}: 10/12/17/14); green and red boxes contrast \texttt{Qwen3.5-27B} against \texttt{Gemma4-31B}. (c)~Turn counts for the $5\times 4$ \texttt{DeepSeek-Flash} component-removal matrix across lookup (\texttt{Q02}, \texttt{Q04}) and modelling (\texttt{Q12}, \texttt{Q15}, \texttt{Q17}) tasks under a 40-turn cap. The \emph{No skill} condition hides both the workflow and the catalogue. Solid \texttt{FAIL} marks an early failure, dotted \texttt{F*} a command-format miss despite passing all physical checks, and \texttt{40t (P)} a pass at turn 40. (d)~Matched-budget removal on \texttt{qwen4:35b-a3b} under a 35-turn cap.}
  \label{fig:llm}
\end{figure}

Table~\ref{tab:llm} and Fig.~\ref{fig:llm}(c)--(d) show how task completion and turn counts vary with access to the catalogue, workflow instructions and documentation. Equipped with the full skill, \texttt{DeepSeek-Flash} solves every tier end to end: \textbf{17/17} on \texttt{L0}--\texttt{L2} (mean $15.6$ turns per task), \textbf{3/3} on \texttt{L3} kinematic assembly probes, and \textbf{3/3} on \texttt{L4} multi-loop industrial assemblies (Table~\ref{tab:llm}(a)). Crucially, on the two multi-loop \texttt{L4} assemblies (the 7-body double-wishbone suspension and 3-RRS parallel platform), an initial run without a Python numerical calculation tool terminated at turns 12--13 after exhausting per-turn output length while attempting to solve 3D loop-closure trigonometry in chain-of-thought text; granting Python numeric assistance enabled \texttt{DeepSeek-Flash} to close both spatial loops and pass multi-solver $SO(3)$ verification in 43--45 turns (under the 55-turn cap). The entire task ladder---including translation to the unseen proprietary DAE solver---is therefore solvable within the workflow.

We compared all four configurations on five representative tasks using \texttt{DeepSeek-Flash} (Fig.~\ref{fig:llm}(c)).
\begin{itemize}
  \item \textbf{Catalogue removal (\texttt{no\_catalog}):} On the contact-mapping lookup task (\texttt{Q02}), withholding the 377-concept catalogue forces the agent to search raw MuJoCo documentation across 27 turns (vs.\ 11 turns with the catalogue; $109.1$~s vs.\ $65.8$~s, prompt token usage rising from $4.92\times 10^5$ to $7.90\times 10^5$). Although it recovers \texttt{solref}/\texttt{solimp} and friction parameters, it proposes an external \texttt{xfrc\_applied} stepping loop instead of MuJoCo's stage-synchronous \texttt{mjcb\_passive} callback---an error that breaks RK4 sub-stage force consistency---and fails the task. Across all three modelling tasks (\texttt{Q12}, \texttt{Q15}, \texttt{Q17}), physical trajectories remain accurate, but \texttt{Q15} and \texttt{Q17} miss strict grading (\texttt{F*}) on the cross-verification command check.
  \item \textbf{Joint removal of the workflow and catalogue.} \texttt{DeepSeek-Flash} passed all five tasks in both the \texttt{full} and \texttt{no\_skill} arms. Across the three modelling tasks (\texttt{Q12}, \texttt{Q15}, \texttt{Q17}), it averaged $15.3$ turns with both resources available and $29.3$ with both hidden. The \texttt{no\_skill} arm retained documentation and CLI access, allowing iterative testing as described by Shi and Zhang~\cite{Shi2026CAEHarness}. With only the CLI available (\texttt{no\_skill\_no\_docs}), the model failed \texttt{Q15} at the 40-turn cap and passed \texttt{Q17} on turn 40.
\end{itemize}

On open-weight \texttt{qwen4:35b-a3b} under matched 35-turn caps (Fig.~\ref{fig:llm}(d) and Table~\ref{tab:llm}(b)), dependence on structured guidance is far steeper. Withholding the catalogue drops \texttt{Q02} accuracy by \textbf{56.7 percentage points (pp)} (losing both \texttt{solref} and callback semantics), while restricting access to the CLI alone lowers \texttt{Q12} and \texttt{Q15} by \textbf{55.5~pp} and \textbf{25.4~pp} (same-denominator drops of $66.7$, $53.8$, and $25.0$~pp), with all three removal runs exhausting the turn budget.

\subsection{Open-weight sweep and execution bottlenecks}

To assess how cross-solver modelling performance scales across open-weight architectures, Fig.~\ref{fig:llm}(a)--(b) evaluates 16 local models spanning $4\text{B}$ to $117\text{B}$ total parameters across one representative task per tier \texttt{L0}--\texttt{L3} (Table~\ref{tab:models_appendix}). On the symmetric Common-49 denominator, equipping the skill lifts aggregate accuracy from $41.6\%$ to $47.1\%$ ($+5.5$~pp); on the strictly budget-matched \texttt{L0}--\texttt{L2} subset, Common-36 accuracy rises from $51.4\%$ to $59.0\%$ ($+7.6$~pp; Table~\ref{tab:llm}), confirming that the larger \texttt{L3} turn cap does not inflate the overall gain. More importantly, the per-model gains exhibit a clear threshold rather than a uniform shift. Because the two models that never invoke the skill still vary by $2$--$6$~pp on the aggregate four-tier Common-49 score across single runs (\texttt{qwen3:14b} $+2.6$~pp; \texttt{devstral-small-2} $-3.6$~pp, though single-tier variation on \texttt{devstral-small-2} reaches $-25.6$~pp on \texttt{L0} and $+16.2$~pp on \texttt{L2}), most weaker checkpoints remain within single-run decoding noise, and several dip slightly on \texttt{L1} because reading skill instructions consumes turns without leading to solver execution. Once a model crosses the multi-turn tool-use threshold, however, the skill unlocks full task completion: all \textbf{6/64} strict task passes occur under \texttt{+Skill} (versus $0/64$ in \texttt{Bare}), led by \texttt{Qwen3.5-27B} ($+40.8$~pp, passing $3/4$ tasks and reaching $100\%$ across \texttt{L0}--\texttt{L2}), \texttt{Qwen3.8-27B} ($2/4$), and \texttt{Qwen3.5-35B} ($1/4$).

Across the full 16-model sweep, linear total parameter count shows no correlation with task accuracy ($r_{\text{tot}} = -0.01$, $p=0.96$), because large sparse MoE checkpoints with only $3$--$5$~B active parameters per token---such as \texttt{GPT-OSS-120B}, \texttt{GLM-4.7-Flash}, and \texttt{Qwen3-Coder-30B}---consistently stall during multi-step model construction. As an exploratory subgroup analysis over the ten recent skill-compliant checkpoints using $\log_{10}(\text{parameters})$, total parameter count remains uninformative ($r_{\text{tot}} = 0.028$, $p=0.94$; linear $-0.159$), whereas $\log_{10}$ active parameter count correlates positively with both \texttt{L0}--\texttt{L2} accuracy ($r_{\text{act}} = 0.762$, $p=0.010$; nonparametric Spearman $\rho = 0.578$, $p = 0.080$, non-significant at $\alpha = 0.05$) and graded end-to-end solver execution ($r_{\text{act,solver}} = 0.808$, $p=0.005$ with half-credit \texttt{MBD}$=0.5$; strict binary pass $r = 0.653$, $p=0.041$; Table~\ref{tab:llm}). High-capacity dense tool-trained models therefore outperform sparse MoE models that carry much larger total weights.

\begin{figure}[t]
  \centering
  \includegraphics{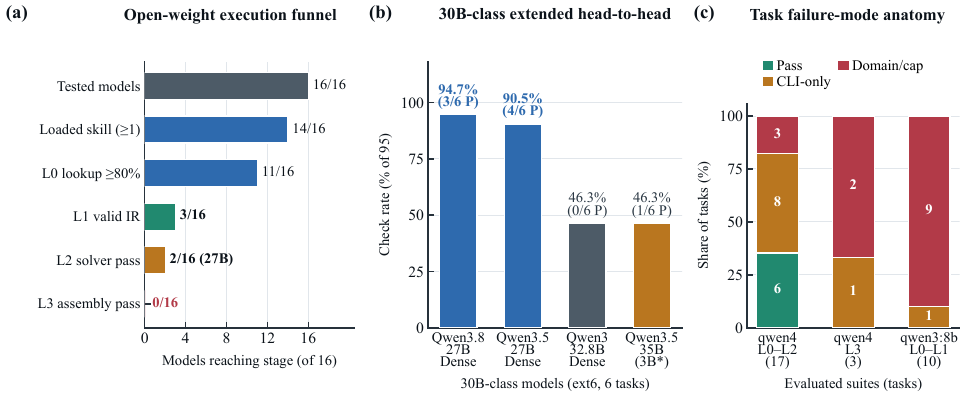}
  \caption{Open-weight execution bottlenecks and task-level failure breakdown. (a)~Progressive execution funnel across 16 open-weight models under \texttt{+Skill}: most load the skill ($14/16$) and score $\ge 80\%$ on \texttt{L0} lookup ($11/16$), but only three author valid \texttt{L1} canonical models, two pass \texttt{L2} multi-solver execution (\texttt{Qwen3.5-27B}, \texttt{Qwen3.8-27B}), and zero pass \texttt{L3}. (b)~On \texttt{ext6} (6 tasks, 95 checks, 25-turn cap), the two dense 27B models passed approximately twice as many checks as the earlier dense 32.8B model and the 35B MoE model with 3B active parameters. (c)~Task-level failure breakdown separating strict passes, physically sound CLI-only misses (failing solely on a subcommand-format check with all physics/file checks passing), and domain/turn-cap/file failures across \texttt{qwen4:35b-a3b} and \texttt{qwen3:8b}.}
  \label{fig:llm_funnel}
\end{figure}

Tracking all 16 models through the workflow exposes a steep execution funnel (Fig.~\ref{fig:llm_funnel}(a)). Although 14 models load the skill and 11 score at least $80\%$ on \texttt{L0} lookup, only three produce a valid \texttt{L1} canonical model, only two pass \texttt{L2} cross-solver verification, and none complete \texttt{L3}. Run logs show that the \texttt{L1} drop arises from three distinct failure modes: six models exhaust the 25-turn cap while iterating over canonical JSON syntax errors, four stop early without ever invoking a solver, and three hit runtime cutoffs after making substantive progress---including \texttt{Gemma4-31B}, which finishes the MuJoCo simulation before timing out prior to reporting the final displacement and velocity.

Comparing \texttt{Qwen3.5-27B} against \texttt{Gemma4-31B} (green and red highlights in Fig.~\ref{fig:llm}(b)) further shows that parameter capacity alone does not guarantee completion under practical time budgets. Both checkpoints load the skill reliably and score $90$--$100\%$ on \texttt{L0}. Yet \texttt{Qwen3.5-27B} finishes \texttt{L1} in 11 turns and sustains $100\%$ through \texttt{L2}, whereas \texttt{Gemma4-31B} spends roughly $40$--$65$~s per turn on verbose reasoning and hits the wall-clock limit on both \texttt{L2} and \texttt{L3} before executing cross-verification. Per-turn reasoning latency therefore separates viable local agents from stalled ones even at comparable active capacity.

\subsection{Architecture comparison, failure modes, and the closed-loop bottleneck}
\label{sec:failure_breakdown}

To separate architecture from training generation at a comparable $\approx 30\text{B}$ memory footprint, Fig.~\ref{fig:llm_funnel}(b) compares four models on the 6-task \texttt{ext6} suite under a matched 25-turn cap (Table~\ref{tab:llm}(a)). The newer dense \texttt{Qwen3.8-27B} and \texttt{Qwen3.5-27B} passed $90/95$ (\textbf{94.7\%}) and $86/95$ (\textbf{90.5\%}) checks, respectively, with $3/6$ and $4/6$ strict task passes. Both check rates were approximately twice the $46.3\%$ ($44/95$) achieved by each of the other two models, the earlier dense \texttt{Qwen3-32B} ($0/6$ strict passes) and the 3B-active MoE \texttt{Qwen3.5-35B} ($1/6$). \texttt{Qwen3.5-27B} satisfies all physical and deck-generation checks on \textbf{5/6 tasks} (hitting its final turn only before printing the closing summary), and \texttt{Qwen3.8-27B} likewise achieves dual-solver parity on five tasks with only minor summary or inertia-expression slips, whereas \texttt{Qwen3.5-35B} exhausts the turn cap on all three added tasks without producing solver output.

Both checkpoint architecture and budget allowance contribute to the $45.5$-pp gap in Table~\ref{tab:llm}(a) between \texttt{qwen4:35b-a3b} and \texttt{Qwen3.5-35B}: although both activate $\approx 3.0$B parameters per token, \texttt{qwen4:35b-a3b} augments its 35.0B MoE backbone with $\approx 21.4$B per-layer N-gram embedding tables (56.4B total; Table~\ref{tab:models_appendix}) and ran under a 35-turn allowance without short wall-clock cutoffs, whereas \texttt{Qwen3.5-35B} (34.7B total) was evaluated under a 25-turn cap and tight wall-clock limits that truncated multi-turn recovery on every added task.

Examining individual failed checks across \texttt{qwen3:8b} and \texttt{qwen4:35b-a3b} clarifies how failure modes shift with model scale (Fig.~\ref{fig:llm_funnel}(c)). At the small-model scale, \texttt{qwen3:8b} passes $0/10$ \texttt{L0}--\texttt{L1} tasks ($55/123$, $44.7\%$; or $52/116$, $44.8\%$ and $0/9$ on pure cross-solver tasks after excluding one single-solver \texttt{L1} baseline task), with nine of the ten failures (eight of nine pure cross-solver tasks) caused by missing solver files, skipped skill loads, or erroneous physical quantities. At the mid-tier scale, the pattern reverses: on \texttt{L0}--\texttt{L2}, \texttt{qwen4:35b-a3b} passes $91.8\%$ of checks yet only $6/17$ tasks strictly ($219/236$, $92.8\%$ on the 16 pure cross-solver tasks), because \textbf{eight of its 11 misses ($72.7\%$) pass every non-CLI check} (comprising three \texttt{L0} catalogue/dry-run tasks without dynamic solving and five dynamic modelling tasks) and fail solely on an auxiliary CLI subcommand-format rule. Combining strict passes with these CLI-only misses gives \textbf{82.4\% ($14/17$, or $14/16 = 87.5\%$ on pure cross-solver tasks)} passing all physical, numerical, and file-output checks, with genuine numerical failures confined to three tasks that exhaust the 35-turn budget.

On the \texttt{L3} kinematic assembly probes, however, a sharp geometric barrier emerges. On the free-floating 6-DOF spacecraft docking task (no joint-closure equations), \texttt{qwen4:35b-a3b} finishes in 24 turns and passes \textbf{9/10 checks} (missing only one CLI subcommand format check). On the two kinematically coupled multi-body assembly tasks---the tilted open-chain nonlinear double pendulum (requiring exact trigonometric joint-anchor closure) and the planar closed-loop crank-slider bumper---it exhausts all 45 turns without obtaining converged trajectories. The same barrier holds across all 16 open-weight models on the closed-loop crank-slider probe (\textbf{0/16} passes), where even the strongest dense checkpoints run out of wall-clock time, reasoning tokens, or interaction turns while manually editing joint coordinates. Together with \texttt{DeepSeek-Flash}'s own need for Python numerical assistance on the multi-loop \texttt{L4} assemblies, these results extend the single-shot spatial-geometry findings of Gerstmayr et~al.~\cite{Gerstmayr2026MecEng} to multi-turn cross-solver agents: deterministic conversion skills already give mid-tier open-weight models high physical reliability on open-chain mechanisms, whereas solving coupled nonlinear loop-closure equations $\mathbf{\Phi}(\mathbf{q}_0,0)=\mathbf{0}$ to $10^{-6}$ (Eq.~\eqref{eq:ic_gate}) via iterative text edits remains the decisive barrier at \texttt{L3}.

\section{Discussion}
\label{sec:discussion}

\subsection{Implications for agent-assisted multibody modelling}

Taken together, the deterministic conversion study (Section~\ref{sec:verifier_val}) and the multi-tier agent experiments (Section~\ref{sec:llm}) clarify how domain skills and model choices govern practical deployment in computational multibody dynamics. First, a structured multibody skill does not act uniformly across model tiers. On small or weakly tool-aligned models, procedural guidance adds context and turn overhead without enabling completed simulations. In the open-weight sweep, all six strict passes occurred with the full skill. On the three modelling tasks in the ablation study, \texttt{DeepSeek-Flash} used roughly half as many turns with the workflow and catalogue available as with both hidden. This comparison measures their combined contribution. On \texttt{Q02}, removing the catalogue alone led the model to substitute an external force loop for a stage-synchronous callback. For engineering groups running local agents on workstation GPUs, the controlled 30B comparisons and active-parameter trends point to a direct hardware rule: dense active capacity paired with multi-turn tool training and low per-turn reasoning latency matters far more than headline total parameter count in sparse MoE architectures.

Two concrete workflow improvements follow directly from the failure analysis. Because mid-tier open-weight models already reach much higher physical validity than strict workflow compliance, practical CAE harnesses should avoid brittle rules on auxiliary CLI phrasing and instead attach automated $SO(3)$ cross-verification hooks directly to the projection command. More fundamentally, just as stages \texttt{S3} and \texttt{S4} relieved the language model of error-prone inertia transforms and orientation post-processing, breaking the \texttt{L3} closed-loop ceiling requires offloading kinematic assembly into stage \texttt{S2}. Pairing the residual check in Eq.~\eqref{eq:ic_gate} with a deterministic nonlinear assembly solver---for example, damped Newton--Raphson projection onto $\mathbf{\Phi}(\mathbf{q}_0,0)=\mathbf{0}$---would let an agent specify an approximate mechanism layout and receive a kinematically consistent initial state automatically.

From a multibody-software standpoint, the framework also shows that canonical IR projection combined with read-only semantic indexing bridges pretraining gaps without model fine-tuning~\cite{Wang2026ChronoLLM} or unstructured manual retrieval~\cite{Baumann2026RAG}. The closed-source in-house DAE solver---entirely absent from LLM pretraining corpora and carrying 72 isolated open records---was modelled, converted, and cross-verified through \texttt{L4} on equal footing with established public solvers, indicating direct transferability to legacy industrial codes. Equally important, the solver-level differences documented in Table~\ref{tab:pitfalls}---including compliant cut-joint scaling in MuJoCo, \texttt{first\_order} bushing approximations, and index-3 integrator sensitivity on $C^0$ bumpstops---confirm that automated cross-solver verification cannot rely on a single global tolerance. Recording machine-readable realization contracts alongside trajectories allows both agents and analysts to distinguish expected formulation differences from genuine modelling errors.

\subsection{Scope boundaries and methodological limitations}

Several methodological boundaries govern the interpretation of the agent benchmarks. Each evaluation cell represents a single run ($n=1$), with non-loading models showing $2$--$6$~pp decoding variation, and the 49 domain checks in the 16-model sweep are clustered across four tasks rather than 49 independent trials. We therefore treat small per-model differences within $\pm 6$~pp as noise and base our conclusions strictly on large, consistent contrasts: the $0/64$ versus $6/64$ pass separation, the approximately twofold difference in \texttt{ext6} check rates, the $25$--$57$~pp matched-budget ablations, and the active-parameter correlation among compliant checkpoints. Similarly, the slightly larger turn and token allowance granted to \texttt{+Skill} on \texttt{L3} does not affect the budget-matched \texttt{L0}--\texttt{L2} comparison, and observing $0/16$ passes on \texttt{L3} despite that larger allowance reinforces the conclusion that closed-loop spatial assembly is a structural barrier rather than a marginal budget artifact. Finally, \texttt{DeepSeek-Flash} serves as a solvability witness across \texttt{L0}--\texttt{L4} rather than a cross-vendor ranking, and all Section~\ref{sec:llm} ablations execute within the canonical IR CLI rather than against zero-shot raw solver syntax generation, whose convention hazards are established independently by Table~\ref{tab:pitfalls} and Refs.~\cite{Gerstmayr2024LLM,Gerstmayr2026MecEng}.

On the physical modelling side, the executable \texttt{mbd.text/1} profile currently covers 60 rigid-body concepts under forward projection and does not support reverse import from legacy native decks. Flexible bodies, frictional contact, and co-simulation interfaces are indexed in the 377-concept catalogue for lookup and capability awareness, but lie outside the current executable projectors and are refused explicitly rather than approximated. Extending typed projectors to these domains while preserving explicit realization contracts remains an important direction for future work.

\section{Conclusions}
\label{sec:conclusions}

A cross-solver multibody domain skill (\texttt{multibody-backends}) was developed to let language-model agents author a rigid-body mechanism once in a solver-neutral canonical IR (\texttt{mbd.text/1}), project it forward across heterogeneous solvers under explicit realization contracts and refusal boundaries, and cross-verify COM positions and spatial orientations on $SO(3)$. By combining a read-only 377-concept semantic union catalogue, pre-solve kinematic closure checks, and automated convention transforms, the architecture decoupled mechanical modelling intent from solver syntax and eliminated unannounced approximations across five backends.

Deterministic validation confirmed that the conversion layer achieved sub-micrometre median agreement on exact-contract elementary laws, passed all 18 position-and-orientation checks across six multibody assemblies, established a licence-free Exudyn--MuJoCo verification path ($27/27$ admissible elementary laws once the \texttt{soft} cut-joint scale is tightened), and satisfied every admissible IFToMM benchmark---including equilibrium modal linearization and collinear-crossing mechanisms---across all five solvers. In agent evaluations, \texttt{DeepSeek-Flash} solved all \texttt{L0}--\texttt{L4} tiers end to end ($17/17$, $3/3$, and $3/3$). In the ablation study, \texttt{DeepSeek-Flash} averaged $15.3$ turns per modelling task with the workflow and catalogue available, compared with $29.3$ when both were hidden. Across 16 open-weight models, the skill delivered a threshold-dependent gain (yielding all $6/64$ strict task passes and raising budget-matched \texttt{L0}--\texttt{L2} Common-36 accuracy from $51.4\%$ to $59.0\%$), while the controlled 30B \texttt{ext6} comparison and compliant-model trends confirmed that dense active capacity paired with multi-turn tool training ($r_{\text{act,solver}} = 0.808$) outperforms sparse MoE total parameter count at equal memory footprints.

Task-level failure analysis further showed that mid-tier open-weight models already attain high physical reliability on open-chain and single-expression tasks (\texttt{L0}--\texttt{L2}: $82.4\%$ physical validity on \texttt{qwen4:35b-a3b}, where $72.7\%$ of strict misses are command-format errors), whereas iterative text-based closure of coupled nonlinear loops at \texttt{L3} remains unsolved across all 16 open-weight models ($0/16$). Future work will embed a deterministic nonlinear kinematic assembly solver into stage \texttt{S2}, extend typed projectors toward flexible bodies and frictional contact already indexed in the catalogue, and conduct multi-seed, matched-budget agent benchmarks as open-weight multi-step planning matures.

\backmatter

\bmhead{Funding}
This work was supported by the School of Aerospace Engineering, Tsinghua University.

\bmhead{Author contributions}
Z.~Qi designed the framework, implemented the canonical conversion and verification layer, ran the multi-solver and agent evaluations, and drafted the manuscript. Z.~Xiao contributed to benchmark curation, formal verification, and manuscript revision. G.~Ren supervised the research, guided the multibody formulation and verification methodology, and reviewed the manuscript.

\bmhead{Data and code availability}
Benchmark results and summary statistics are reported in full within the article and appendix tables. A sanitized, licence-free reproduction package---containing the \texttt{mbd.text/1} schema, public solver semantic catalogue subset, pre-solve closure and Exudyn--MuJoCo $SO(3)$ verification scripts, canonical benchmark models, and Lean~4 formal verification proofs---will be released publicly with a subsequent revision; proprietary in-house DAE solver binaries and commercial solver decks are excluded, and supporting data are available from the corresponding author on reasonable request.

\bmhead{Competing interests}
The authors declare that they have no competing interests.

\begin{appendices}
\section{Evaluated language models and solver configurations}
\label{app:models}
\setcounter{table}{0}
\renewcommand{\thetable}{A\arabic{table}}
\renewcommand{\theHtable}{A\arabic{table}}

Table~\ref{tab:models_appendix} documents the exact checkpoint identifiers, manifest digests, architectures, parameter counts, quantization and runtime configurations, and evaluated task suites for all 18 language models tested in Section~\ref{sec:llm}. Table~\ref{tab:solver_settings} records the effective solver configurations and provenance tiers (\textbf{[D]} default automatic projection, \textbf{[C]} catalogue-advised option rules, and \textbf{[T]} per-case singular-crossing tuning) corresponding to Table~\ref{tab:iftomm}.

\input{tables/tabA1_models}
\input{tables/tabA1_solver_settings}
\end{appendices}

\bibliography{refs}

\end{document}

%% file: tables/tab1_prior_art.tex
\begin{table}[htbp]
\centering
\caption{Positioning of the proposed cross-solver multibody domain skill relative to neutral exchange schemas, FMI/SSP co-simulation standards, pairwise importers, single-solver language-model studies, and modular CAE agent skills.}
\label{tab:prior_art}
\scriptsize
\setlength{\tabcolsep}{3.0pt}
\begin{tabularx}{\linewidth}{@{}>{\raggedright\arraybackslash}p{2.90cm}>{\raggedright\arraybackslash}p{2.40cm}>{\raggedright\arraybackslash}p{2.55cm}>{\raggedright\arraybackslash}p{1.90cm}>{\raggedright\arraybackslash}X>{\raggedright\arraybackslash}p{2.35cm}@{}}
\toprule
Approach & Representation & Solvers bridged & Realization contract & Verification metric & Agent support \\
\midrule
MbsML / MbsLab \& MechXML \cite{Gonzalez2006Benchmarking,Gonzalez2007Interoperability,Vidal2005MechXML} & XML neutral schema & MbsLab / Adams / SimMechanics & No & Archival references & Manual exchange \\\addlinespace[1.5pt]
Ontology / SysML-MBS \cite{KortelainenMikkola2010,KortelainenMikkola2013} & Semantic OWL / UML & Conceptual / partial & Partial (structural) & No & Manual rules \\\addlinespace[1.5pt]
Modelica MultiBody \cite{Otter2003Modelica} & Acausal equational & Modelica compilers & Single family & No & None \\\addlinespace[1.5pt]
FMI 2.0/3.0 + SSP \cite{Blochwitz2012FMI,Junghanns2021FMI3,SSP2019Standard} & Compiled FMU + SSP & Black-box FMUs & Interface-level & No & None \\\addlinespace[1.5pt]
Chrono Adams parser \cite{Tasora2016Chrono} & One-way \texttt{.adm} import & Adams $\to$ Chrono & Implicit & No & None \\\addlinespace[1.5pt]
Single-solver multibody LLMs \cite{Gerstmayr2024LLM,Moltner2026SelfValidation,Gerstmayr2026MecEng,Wang2026ChronoLLM,Baumann2026RAG} & Native script / RAG & Single solver (Exudyn/SciPy, Chrono, Pasimodo) & No & Graph / single-solver reference & Prompt, RAG, or fine-tuning \\\addlinespace[1.5pt]
Modular CAE / mech.-eng.\ skills \cite{Shi2026CAEHarness,Chandrasekhar2026MESkills} & Skill docs + scripts & Single tool per skill (CAD, CFD, FEM, linkages) & No & Domain unit / solver checks & Tool-use harness / skills \\\addlinespace[2.0pt]
\textbf{This work (domain skill)} & \textbf{JSON IR (\texttt{mbd.text/1}) + 377-concept catalogue} & \textbf{5 heterogeneous} (3 DAE + 2 minimal/symbolic) & \textbf{6 classes + explicit refusal} & \textbf{SI $SO(3)$-Hermite + IFToMM benchmarks} & \textbf{Procedural S1--S4 skill + contract loop} \\
\bottomrule
\end{tabularx}
\end{table}

%% file: tables/tab2_backends.tex
\begin{table}[htbp]
\centering
\caption{Five heterogeneous multibody backends targeted by forward projection from \texttt{mbd.text/1}. The first four are indexed in the 377-concept semantic union catalogue (Stmt.: native statements; Nat.: native \texttt{exact} concepts; Alt.: composite, regularized, or callback realizations; None: unsupported concepts; Open: unresolved option--target records). Refusal boundaries distinguish solver mathematical limits (\textbf{[S]}) from current projector scope (\textbf{[P]}). $^{\dagger}$Exudyn~1.14.6 implements the 60-concept rigid-body profile directly without catalogue indexing.}
\label{tab:backends}
\scriptsize
\setlength{\tabcolsep}{2.5pt}
\begin{tabularx}{\linewidth}{@{}>{\raggedright\arraybackslash}p{1.85cm}>{\raggedright\arraybackslash}p{2.75cm}>{\raggedright\arraybackslash}p{1.68cm}rrrrr@{\hspace{6pt}}>{\raggedright\arraybackslash}X@{}}
\toprule
Backend & Formulation & Target format & Stmt. & Nat. & Alt. & None & Open & Refusal boundaries (\textbf{[S]} solver vs.\ \textbf{[P]} projector) \\
\midrule
In-house DAE & Max.-coord.\ Index-3 DAE (BDF) & Native deck & 411 & 267 & 72 & 38 & 72 & \textbf{[S]} \texttt{explicit\_rk\_fixed}; \textbf{[P]} offset bushing, distance constr. \\\addlinespace[1.0pt]
MSC Adams 2020 & Index-3/SI2 DAE (GSTIFF/HHT) & \texttt{.adm} / \texttt{.acf} & 412 & 273 & 84 & 20 & 11 & \textbf{[S]} \texttt{explicit\_rk\_fixed}; \textbf{[P]} non-revolute speed drive \\\addlinespace[1.0pt]
MuJoCo 3.3.3 & Min.-coord.\ tree + soft eq.\ (RK4) & MJCF (\texttt{.xml}) & 356 & 165 & 173 & 39 & 9 & \textbf{[S]} zero inertia ($I=0$), modal flex; \textbf{[P]} pt--line/plane dist. \\\addlinespace[1.0pt]
Simscape R2023b & Symbolic min./DAE (\texttt{ode15s}/\texttt{ode4}, local) & XML / \texttt{.m} & 317 & 186 & 151 & 40 & 22 & \textbf{[P]} pt--line dist., general \texttt{reaction\_body} load, unsupported expr.\ ops \\\addlinespace[1.0pt]
Exudyn 1.14.6$^{\dagger}$ & Open-source max.-coord.\ DAE (Gen.-$\alpha$) & \texttt{MainSystem} & \multicolumn{5}{c@{\hspace{6pt}}}{\begin{tabular}[t]{@{}c@{}}\textit{Direct IR projector}\\\textit{(27/34 laws; 7/7 IFToMM)}\end{tabular}} & \textbf{[P]} universal/Hooke/perp.\ joints, pt--line/plane dist., time-expr.\ \texttt{prescribed\_motion}, \texttt{reaction\_body} \\
\bottomrule
\end{tabularx}
\end{table}

%% file: tables/tab5_iftomm.tex
\begin{table}[!htbp]
\centering
\caption{Five-solver verification across seven IFToMM benchmark mechanisms projected from one canonical \texttt{mbd.text/1} file per mechanism (including both $I=0$ and regularized $I=10^{-8}\text{ kg\,m}^2$ planar-pendulum setups). Topology $(n_b, n_c, f, n_{\text{red}})$ lists moving bodies, scalar constraints, net DOF ($f=6n_b-n_c+n_{\text{red}}$), and redundant constraints. Every admissible solver run satisfies the corresponding IFToMM official criterion.}
\label{tab:iftomm}
\fontsize{7.0}{7.9}\selectfont
\renewcommand{\arraystretch}{0.80}
\setlength{\tabcolsep}{1.80pt}
\begin{tabularx}{\linewidth}{@{}>{\raggedright\arraybackslash}X c@{\hspace{5pt}}>{\raggedright\arraybackslash}p{2.25cm}ccccc@{}}
\toprule
IFToMM benchmark & $(n_b,n_c,f,n_{\text{red}})$ & Metric [unit] & In-house & Adams & MuJoCo & Simscape & Exudyn \\
\midrule
Planar pend.\ ($I=0$) & (1,5,1,0) & $|\Delta E|$ [J] & $1.8\times 10^{-6}$ & $3.9\times 10^{-8}$ & \textit{refused ($I=0$)} & $5.6\times 10^{-11}$ & $2.9\times 10^{-6}$ \\
Planar pend.\ ($I=10^{-8}$) & (1,5,1,0) & $|\Delta E|$ [J] & $2.0\times 10^{-6}$ & $3.4\times 10^{-9}$ & $3.9\times 10^{-13}$ & $4.1\times 10^{-11}$ & $2.9\times 10^{-6}$ \\
Four-bar (eq.\ lin.) & (3,20,1,3) & $\|\boldsymbol{\mu}-\boldsymbol{\mu}_{121}\|_2$ [s$^{-1}$] & \begin{tabular}[c]{@{}c@{}}$4.1\times 10^{-7}$\\(0 spurious)\end{tabular} & \begin{tabular}[c]{@{}c@{}}$4.4\times 10^{-6}$\\(0 spurious)\end{tabular} & \begin{tabular}[c]{@{}c@{}}$4.2\times 10^{-6}$\\(4 spurious)\end{tabular} & \begin{tabular}[c]{@{}c@{}}$6.2\times 10^{-8}$\\(0 spurious)\end{tabular} & \begin{tabular}[c]{@{}c@{}}$1.4\times 10^{-8}$\\(0 spurious)\end{tabular} \\\addlinespace[0.6pt]
Four-bar (transient) & (3,20,1,3) & $\max|\Delta\phi|$ [rad] & $1.3\times 10^{-7}$ & $1.0\times 10^{-7}$ & $2.2\times 10^{-12}$ & $1.5\times 10^{-11}$ & $3.4\times 10^{-8}$ \\
6R Bricard (energy) & (5,30,1,1) & $|\Delta E|$ [J] & $1.6\times 10^{-6}$ & $6.5\times 10^{-7}$ & $1.4\times 10^{-7}$ & $3.1\times 10^{-8}$ & $1.6\times 10^{-6}$ \\
6R Bricard ($P_2$, ref.\,72) & (5,30,1,1) & $\max\|\Delta\mathbf{r}_{P_2}\|$ [mm] & 0.348 & 0.349 & 0.349 & 0.349 & 0.346 \\
6R Bricard (parity) & (5,30,1,1) & $\max\|\Delta\mathbf{r}\|$ [m] & $2.9\times 10^{-6}$ & Ref.\ (0) & $1.0\times 10^{-7}$ & $1.2\times 10^{-7}$ & $2.1\times 10^{-6}$ \\
Stiff flyball gov. & (4,20,4,0) & Rel.\ RMS (ref.\,116) & $1.8\times 10^{-6}$ & $1.3\times 10^{-6}$ & $1.2\times 10^{-6}$$^{\star}$ & $1.2\times 10^{-6}$ & $3.2\times 10^{-6}$ \\
Andrews ($|\Delta U|$) & (7,50,1,9) & $|\Delta U|$ [J] & $1.9\times 10^{-6}$ & \begin{tabular}[c]{@{}c@{}}$5.7\times 10^{-6}$\\$5.6\times 10^{-9}$$^{\dagger}$\end{tabular} & $2.4\times 10^{-6}$ & $6.1\times 10^{-9}$ & $6.4\times 10^{-6}$ \\\addlinespace[0.6pt]
Double 4-bar ($|\Delta E|$) & (5,35,1,6) & $|\Delta E|$ [J] & $1.2\times 10^{-3}$ & \begin{tabular}[c]{@{}c@{}}$1.8\times 10^{-3}$\\$1.3\times 10^{-5}$$^{\dagger}$\end{tabular} & $2.7\times 10^{-6}$ & $3.7\times 10^{-6}$$^{\S}$ & $3.1\times 10^{-4}$ \\\addlinespace[0.6pt]
Double 4-bar (ref.\,79) & (5,35,1,6) & $\max|x_1-x_{79}|$ [mm] & 0.83 (10\,$\parallel$) & \begin{tabular}[c]{@{}c@{}}4.94 (10\,$\parallel$)\\0.56$^{\dagger}$ (10\,$\parallel$)\end{tabular} & 0.60 (10\,$\parallel$) & 0.58 (10\,$\parallel$)$^{\S}$ & 0.62 (10\,$\parallel$) \\\addlinespace[0.6pt]
Mult.\ 4-bar (55 b.)$^{\ddagger}$ & (55,400,5,75) & Peak $|\Delta E|$ [J] & $0.595$ & $0.640$ & $1.48\times 10^{-4}$ & $7.1\times 10^{-4}$ & $0.132$ \\
\bottomrule\addlinespace[2pt]
\multicolumn{8}{@{}p{\linewidth}@{}}{\scriptsize Archival IDs follow the IFToMM portal (\texttt{ref.\,71/72/79/95/116/121}~\cite{IFToMMBenchmarkPortal}); duration is $T=10$~s ($0.05$~s for Andrews). Official tolerances: pendulum $|\Delta E|<5\times 10^{-5}$~J; Bricard $|\Delta E|<10^{-3}$~J (published scatter $0.35$--$8.06$~mm); flyball rel.\ RMS $\le 10^{-5}$; Andrews work--energy residual $|\Delta U|<10^{-5}$~J; double/55-body 4-bar $|\Delta E|<0.1$/$1.0$~J, where $(10\,\parallel)$ denotes 10 collinear crossings on the parallelogram branch. Row~3 uses the official conjugate-pair 2-norm $\sqrt{2}|\lambda-\lambda_{\text{ref}}|$ against $\boldsymbol{\mu}_{121}=-0.242386\pm 2.133955\mathrm{i}$~s$^{-1}$ across all five backends (Simscape via \texttt{linmod}; MuJoCo adds four high-frequency \texttt{soft}-constraint eigenvalues); row~4 compares crank angle against \texttt{DOP853}. $^{\star}$MuJoCo \texttt{RK4} (implicit schemes give $0.154$). $^{\dagger}$Adams \texttt{GSTIFF/SI2} controls (baseline uses \texttt{HHT} on both Andrews and double 4-bar). $^{\S}$Simscape fixed-step \texttt{ode4} ($h=5\times 10^{-4}$~s; variable-step \texttt{ode23t} at $10^{-7}$ gives $3.8\times 10^{-5}$~J and $0.60$~mm). $^{\ddagger}$At the 55-body collinear bifurcation, all five solvers satisfy $|\Delta E|<1.0$~J under per-case solver options (Table~\ref{tab:solver_settings}); Simscape ($25.1$~mm), MuJoCo ($25.0$~mm), and Exudyn ($51.1$~mm) match \texttt{ref.\,95} within the $56.3$~mm scatter between archival \texttt{ref.\,71} and \texttt{ref.\,95}, whereas in-house ($3.5$~mm through $5$~s, diverging to $198.7$~mm vs.\ \texttt{ref.\,71} by $10$~s) and Adams ($340.2$~mm vs.\ \texttt{ref.\,71} / $349.9$~mm vs.\ \texttt{ref.\,95} by $10$~s) satisfy $|\Delta E|<1.0$~J while accumulating post-bifurcation phase divergence across repeated collinear crossings.}
\end{tabularx}
\end{table}

%% file: tables/tab3_pitfalls.tex
\begin{table}[!htbp]
\centering
\caption{Seven verified cross-solver modelling and numerical pitfalls surfaced during conversion-layer validation, their underlying physical or numerical mechanisms, quantitative impact, and the deterministic rules encoded into the \texttt{multibody-backends} skill and realization contracts.}
\label{tab:pitfalls}
\scriptsize
\setlength{\tabcolsep}{2.4pt}
\renewcommand{\arraystretch}{0.90}
\begin{tabularx}{\linewidth}{@{}>{\raggedright\arraybackslash}p{2.30cm}>{\raggedright\arraybackslash}p{4.35cm}>{\raggedright\arraybackslash}p{3.45cm}>{\raggedright\arraybackslash}X@{}}
\toprule
Mechanism / case & Physical or numerical mechanism & Uncontrolled vs.\ controlled & Encoded skill / contract rule \\
\midrule
Asymmetric 3D pendulum & Off-diagonal product-of-inertia sign convention mismatch ($I_{xy}$ negated without parser error) & $0.101$~m error $\to$ $0.98\,\mu$m ($10^5\times$ reduction) & Automated per-backend inertia layout and sign projection in \texttt{S3} \\\addlinespace[1.5pt]
Stiff flyball governor & MuJoCo implicit integrators mask cross-branch passive damping derivatives during implicit step & Rel.\ RMS $0.154$ $\to$ $1.24\times 10^{-6}$ (with \texttt{RK4}) & Catalogue option advisory pairing cross-branch damping with \texttt{RK4} \\\addlinespace[1.5pt]
Andrews' squeezer & Regularized \texttt{soft} cut-joint compliance scales as $O(\tau^2)$ with time scale $\tau=\texttt{solref[0]}$ & Converges $O(\tau^2)$ to $5.87\times 10^{-7}$~J ($22.3$~nm vs.\ Simscape) & Tag cut joints \texttt{soft}; enforce $\Delta t \le \tau/2$ and verify $\tau$-convergence \\\addlinespace[1.5pt]
6-DOF crane wrist bushing & Sequential-hinge \texttt{first\_order} bushings incur BCH twist vs.\ $SO(3)$ geodesic law at $2.45^\circ$ peak; step-size drift & BCH bound $0.46$~mrad (vs.\ $SO(3)$); MuJoCo vs.\ Adams Cardan $1.89$~mrad $\to$ $69\,\mu$m, $0.37$~mrad ($\Delta t=20\,\mu$s) & Tag \texttt{first\_order} bushings; refine $\Delta t$ before diagnosing mismatch \\\addlinespace[1.5pt]
Suspension bumpstop \& double 4-bar & Non-smooth $C^0$ unilateral stop excites Index-3 \texttt{GSTIFF/I3} error estimators; \texttt{HHT/I3} drifts at crossings & Susp.: $148.9$~mm $\to$ $0.40$--$0.46\,\mu$m; double 4-bar: \texttt{HHT/I3} $4.94\to 0.56$~mm (\texttt{SI2}) & Recommend stabilized Index-2 (\texttt{SI2}) or \texttt{HHT}~\cite{Gear1985SI2,Negrut2007HHT} on $C^0$/crossing models \\\addlinespace[1.5pt]
Four-bar equilibrium linearization & Omitting pre-equilibrated geometric preload stiffness at static equilibrium~\cite{Gonzalez2017Linearization} & $62.7\%$ damped-frequency shift $\to$ $1.4\times 10^{-8}$--$4.4\times 10^{-6}$~s$^{-1}$ & Pre-equilibrate static posture before modal extraction; flag \texttt{soft} spurious poles \\\addlinespace[1.5pt]
55-body multiple four-bar & Rank-deficient collinear bifurcation ($\mathrm{rank}(\mathbf{A})$ drops) stalls naive default DAE settings & Full $10$~s $|\Delta E|<1.0$~J across all 5 solvers ($1.48\times 10^{-4}$--$0.640$~J) & Expose singular-crossing solver options; anchor long-horizon branch to IFToMM refs. \\
\bottomrule
\end{tabularx}
\end{table}

%% file: tables/tab4_llm_protocol.tex
\begin{table}[!htbp]
\centering
\caption{Structure of the language-model agent evaluation suite across difficulty tiers (\texttt{L0}--\texttt{L4}), open-weight sweeps, skill routing, and component-removal ablations. Automated checks evaluate command execution, canonical files and contracts, and numerical agreement without LLM-based judging.}
\label{tab:llm_protocol}
\scriptsize
\setlength{\tabcolsep}{2.6pt}
\renewcommand{\arraystretch}{0.90}
\begin{tabularx}{\linewidth}{@{}>{\raggedright\arraybackslash}p{2.35cm}>{\raggedright\arraybackslash}p{2.55cm}c>{\raggedright\arraybackslash}X@{}}
\toprule
Tier / Benchmark & Scope \& scale & Cap (turns) & Representative tasks \& verified capabilities \\
\midrule
\texttt{L0} Catalogue lookup & 4 tasks (56 checks) & 35--40 & Contact/integrator mapping, cross-solver lookup, and dry-run deck generation without solving. \\\addlinespace[1.2pt]
\texttt{L1} Single-backend run & 6 tasks (67 checks) & 35--40 & Canonical \texttt{mbd.text/1} authoring, initial velocities, applied loads, single-solver execution and analytical check. \\\addlinespace[1.2pt]
\texttt{L2} Multi-solver synthesis & 7 tasks (120 checks)$^*$ & 35--40 & Prescribed drives, expression and unilateral springs, two-body four-solver projection, and $SO(3)$ cross-verification. \\\addlinespace[1.2pt]
\texttt{L3} Kinematic assembly probes & 3 tasks (28 checks) & 40--45 & Multi-body assembly probes: tilted open-chain double pendulum, closed-loop crank-slider bumper, and free-floating 6-DOF spacecraft docking. \\\addlinespace[1.2pt]
\texttt{L4} Industrial assemblies & 3 tasks (frontier ref.)$^{\ddagger}$ & 55 & Multi-loop mechanisms: 7-body wishbone suspension, 3-RRS parallel platform, and 6-DOF industrial crane. \\\addlinespace[1.2pt]
16-model open sweep & 4 tasks (49 domain checks) & 25/30$^{\dagger}$ & One representative task per tier \texttt{L0}--\texttt{L3} (Bare vs.\ \texttt{+Skill}, 128 runs across 7 MoE and 9 Dense models). \\\addlinespace[1.2pt]
30B-class \texttt{ext6} suite & 6 tasks (95 checks) & 25 & Two tasks per tier across \texttt{L0}--\texttt{L2} comparing four 27B--35B open-weight models under identical budgets. \\\addlinespace[1.2pt]
Skill routing \& ablations & 18 prompts; $5\times 4$ + 3 pairs & 35--40 & Trigger routing across 7 co-installed skills (\textbf{18/18}); \texttt{DeepSeek-Flash} ($5\times 4$) and \texttt{qwen4:35b-a3b} (3 pairs) removals. \\
\bottomrule\addlinespace[2pt]
\multicolumn{4}{@{}p{\linewidth}@{}}{\scriptsize $^*$The 17-task \texttt{DeepSeek-Flash} and \texttt{qwen4:35b-a3b} \texttt{L0}--\texttt{L2} suites share 15 common scenarios (225 applicable checks) plus two suite-specific tasks each. $^{\ddagger}$\texttt{L4} tasks are graded by end-to-end multi-solver $SO(3)$ pass/fail against the reference assemblies (solved in 43--45 turns under a 55-turn cap with Python calculation assistance on multi-loop assemblies). $^{\dagger}$In the 16-model sweep, \texttt{L0}--\texttt{L2} use matched 25-turn caps and 5,120-token per-turn output limits (\texttt{num\_predict}, including reasoning tokens) in both arms under 360--720~s wall-clock limits, whereas \texttt{L3} grants 30 turns / 6,144 tokens per turn (\texttt{+Skill}) vs.\ 25 turns / 5,120 tokens per turn (Bare) under 480--840~s wall-clock limits.}
\end{tabularx}
\end{table}

%% file: tables/tab7_llm_benchmark.tex
\begin{table}[!htbp]
\centering
\caption{Quantitative summary of language-model agent evaluations ($n=1$ per cell; model profiles, execution funnel, and failure breakdown appear in Figs.~\ref{fig:llm}--\ref{fig:llm_funnel}). \textbf{(a)}~Full-skill suite performance across \texttt{L0}--\texttt{L4}, the 30B-class \texttt{ext6} suite, and the 16-model sweep. \textbf{(b)}~Component-removal ablations on \texttt{DeepSeek-Flash} (\texttt{Q02}, \texttt{Q04}, \texttt{Q12}, \texttt{Q15}, \texttt{Q17}) and \texttt{qwen4:35b-a3b}. Mean modelling turns cover \texttt{Q12}, \texttt{Q15} and \texttt{Q17}. The \texttt{no\_skill} arm hides both the workflow and the catalogue.}
\label{tab:llm}
\scriptsize
\setlength{\tabcolsep}{1.9pt}
\renewcommand{\arraystretch}{0.86}
\begin{tabularx}{\linewidth}{@{}>{\raggedright\arraybackslash}p{3.25cm}>{\raggedright\arraybackslash}p{2.70cm}c>{\raggedright\arraybackslash}X>{\raggedright\arraybackslash}p{3.00cm}@{}}
\toprule
\multicolumn{5}{@{}p{\linewidth}@{}}{\textbf{(a) Full-skill suite benchmarks, 30B-class \texttt{ext6} comparison, and 16-model sweep}} \\
\midrule
Suite / Study & Model(s) & Cap (turns) & Check rate / full-sample correlation & Strict task pass \\
\midrule
Common 15 / Full 17 (\texttt{L0}--\texttt{L2}) & \texttt{DeepSeek-Flash} & 40 & 225/225 (100.0\%) / 243/243 & \textbf{15/15} common; \textbf{17/17} full \\
Common 15 / Full 17 (\texttt{L0}--\texttt{L2}) & \texttt{qwen4:35b-a3b} & 35 & 208/225 (92.4\%) / 223/243 (91.8\%) & 5/15 common; 6/17 full (8 cmd-only) \\
\texttt{L3} probes / \texttt{L4} assemblies & \texttt{DeepSeek-Flash} & 45/55 & 28/28 (100.0\%) on \texttt{L3}; full \texttt{L4} pass & \textbf{3/3} \texttt{L3}; \textbf{3/3} \texttt{L4} \\
\texttt{L3} assembly probes (3 tasks) & \texttt{qwen4:35b-a3b} & 45 & 17/28 (60.7\%) & 0/3 (1 cmd-only) \\
\texttt{L0}--\texttt{L1} small baseline (10 tasks) & \texttt{qwen3:8b} & 35 & 55/123 (44.7\%) & 0/10 (9 file/physics) \\
30B-class \texttt{ext6} (6 tasks, 95 checks) & \texttt{Qwen3.8}/\texttt{3.5-27B} vs.\ \texttt{Qwen3-32B} / \texttt{3.5-35B} & 25 & \textbf{94.7\%} (90/95), \textbf{90.5\%} (86/95) vs.\ 46.3\% (44/95), 46.3\% (44/95) & \textbf{3/6}, \textbf{4/6} vs.\ 0/6, 1/6 \\
16-model sweep (7 MoE, 9 Dense; 4 tasks, 49 domain checks) & 4B--117B open & 25/30$^{\ddagger}$ & Common-49: $41.6\%\!\to\!47.1\%$; Common-36 (\texttt{L0}--\texttt{L2}): $51.4\%\!\to\!59.0\%$; $r_{\text{tot}}\!=\!-0.01$, $r_{\text{act}}\!=\!0.40^{\S}$ & 3/16 models (\textbf{6/64} \texttt{+Skill}, 0/64 Bare; \textbf{0/16} \texttt{L3}) \\
\midrule
\multicolumn{5}{@{}p{\linewidth}@{}}{\textbf{(b) Component-removal ablations (waiving the single hidden-resource check)}} \\
\midrule
Model / Task & Removed arm & Cap (turns) & Score / turns & Verdict / delta \\
\midrule
\texttt{DeepSeek-Flash} (5 tasks, Fig.~\ref{fig:llm}(c)) & None (\texttt{full}) & 40 & 82/82; 15.3 mean modelling turns & \textbf{5/5} strict pass \\
\texttt{DeepSeek-Flash} (5 tasks) & \texttt{no\_catalog} & 40 & 78/81; 17.7 mean modelling turns & 2/5 strict (3/3$^*$ modelling phys.) \\
\texttt{DeepSeek-Flash} (5 tasks) & \texttt{no\_skill} & 40 & 77/77; 29.3 mean modelling turns ($\approx 1.9\times$) & 5/5 strict pass \\
\texttt{DeepSeek-Flash} (5 tasks) & \texttt{no\_skill\_no\_docs} & 40 & 73/77; Q15 hits cap; Q17 passes at cap & 4/5 strict pass \\
\midrule
\texttt{qwen4:35b-a3b}: Q02 lookup (Fig.~\ref{fig:llm}(d)) & \texttt{no\_catalog} & 35 & 9/10 (90.0\%) $\to$ 3/9 (33.3\%, cap) & \textbf{-56.7~pp} (-66.7~pp$^\dagger$) \\
\texttt{qwen4:35b-a3b}: Q12 drive mech. & \texttt{no\_skill\_no\_docs} & 35 & 11/14 (78.6\%) $\to$ 3/13 (23.1\%, cap) & \textbf{-55.5~pp} (-53.8~pp$^\dagger$) \\
\texttt{qwen4:35b-a3b}: Q15 feedback spring & \texttt{no\_skill\_no\_docs} & 35 & 16/17 (94.1\%) $\to$ 11/16 (68.8\%, cap) & \textbf{-25.4~pp} (-25.0~pp$^\dagger$) \\
\bottomrule\addlinespace[2pt]
\multicolumn{5}{@{}p{\linewidth}@{}}{\scriptsize $^\dagger$Same-denominator delta excluding the waived check from both arms; all six \texttt{qwen4:35b-a3b} cells fail strict completion. $^*$Under \texttt{no\_catalog}, \texttt{Q15} (16/17) and \texttt{Q17} (28/29) pass all solver and physical checks, missing only the cross-verification command check. $^{\ddagger}$See Table~\ref{tab:llm_protocol} for \texttt{L3} turn, per-turn token, and wall-clock caps. $^{\S}$Full-sample ($n=16$) correlations use linear parameter counts against \texttt{+Skill} Common-49 ($p=0.96$ total, $p=0.12$ active; Spearman $\rho_{\text{tot}}=0.23, \rho_{\text{act}}=0.11$). On budget-matched \texttt{L0}--\texttt{L2}, Common-36 rises $296/576$ ($51.4\%$) $\to 340/576$ ($59.0\%$, reflecting 31/48 \texttt{L0}--\texttt{L2} skill loads and 10/16 \texttt{L3} loads) and applicable macro-mean rises $54.8\%\to 62.9\%$; exploratory $\log_{10}(\text{params})$ correlations within the 10 recent skill-compliant checkpoints give $r_{\text{tot}}=0.028$ ($p=0.94$; linear $-0.159$), $r_{\text{act}}=0.762$ ($p=0.010$; non-significant Spearman $\rho=0.578, p=0.080$), and $r_{\text{act,solver}}=0.808$ ($p=0.005$, $\rho=0.758$ with half-credit \texttt{MBD}=0.5; strict binary pass $r=0.653, p=0.041$).}
\end{tabularx}
\end{table}

%% file: tables/tabA1_models.tex
\begin{table}[!htbp]
\centering
\caption{Specifications, manifest digests, and execution settings of all 18 language models evaluated in Section~\ref{sec:llm} (evaluated December~2026). Local open-weight checkpoints run through Ollama's native \texttt{/api/chat} JSON tool-calling interface at temperature $0.6$ with \texttt{q8\_0} KV cache, native reasoning mode enabled on reasoning-capable families, and per-turn output caps (\texttt{num\_predict}) of 5,120 tokens (6,144 for \texttt{+Skill} on \texttt{L3} in the 16-model sweep). Context window (\texttt{num\_ctx}) defaults to 40,960 tokens (24,576 on 117B; 28,672--32,768 when constrained to 24~GB VRAM).}
\label{tab:models_appendix}
\scriptsize
\setlength{\tabcolsep}{1.9pt}
\renewcommand{\arraystretch}{0.86}
\begin{tabularx}{\linewidth}{@{}>{\raggedright\arraybackslash}p{2.68cm}ccrr>{\raggedright\arraybackslash}p{2.55cm}>{\raggedright\arraybackslash}X@{}}
\toprule
Model / checkpoint tag & Family & Arch. & Total (B) & Act.\ (B) & Quant.\ / SHA-256$^{\dagger}$ & Evaluated suites (turn cap) \\
\midrule
\texttt{DeepSeek-Flash} & DeepSeek & Frontier API & --- & --- & Cloud API (Dec~2026)$^{\ddagger}$ & \texttt{L0}--\texttt{L2} 17 (40t), \texttt{L3} 3 (45t), \texttt{L4} 3 (55t), $5\times 4$ abl. \\
\texttt{qwen4:35b-a3b}$^*$ & Qwen4 & MoE+PLE & 56.4$^*$ & 3.0 & \texttt{Q4\_K\_M} (\texttt{2590105c1e3f}) & \texttt{L0}--\texttt{L2} 17 (35t), \texttt{L3} 3 (45t), 3 abl.\ pairs \\\addlinespace[1.5pt]
\texttt{qwen3.5:4b} & Qwen3.5 & Dense & 4.2 & 4.2 & \texttt{Q4\_K\_M} (\texttt{d8b0f5e9760c}) & 16-model sweep \texttt{L0}--\texttt{L3} (25/30t) \\
\texttt{qwen3:8b} & Qwen3 & Dense & 8.2 & 8.2 & \texttt{Q4\_K\_M} (\texttt{500a1f067a9f}) & 16-model sweep; \texttt{L0}--\texttt{L1} 10-task (9 pure-XS, 35t) \\
\texttt{qwen3.5:9b} & Qwen3.5 & Dense & 9.0 & 9.0 & \texttt{Q4\_K\_M} (\texttt{56671c2ab938}) & 16-model sweep \texttt{L0}--\texttt{L3} (25/30t) \\
\texttt{qwen3:14b} & Qwen3 & Dense & 14.8 & 14.8 & \texttt{Q4\_K\_M} (\texttt{bdbd181c33f2}) & 16-model sweep \texttt{L0}--\texttt{L3} (25/30t) \\
\texttt{gpt-oss:20b} & GPT-OSS & MoE & 20.9 & 3.6 & \texttt{MXFP4} (\texttt{f38aa0c53da5}) & 16-model sweep \texttt{L0}--\texttt{L3} (25/30t) \\
\texttt{devstral-small-2} & Devstral & Dense & 24.0 & 24.0 & \texttt{Q4\_K\_M} (\texttt{24277f07f62d}) & 16-model sweep \texttt{L0}--\texttt{L3} (25/30t) \\
\texttt{gemma4:26b} & Gemma4 & MoE & 25.2 & 4.0 & \texttt{Q4\_K\_M} (\texttt{001e5dafc3c7}) & 16-model sweep \texttt{L0}--\texttt{L3} (25/30t) \\
\texttt{qwen3.5:27b} & Qwen3.5 & Dense & 26.9 & 26.9 & \texttt{Q4\_K\_M} (\texttt{64ae5b1d651f}) & 16-model sweep (25/30t), \texttt{ext6} (25t) \\
\texttt{qwen3.8:27b} & Qwen3.8 & Dense & 27.3 & 27.3 & \texttt{Q4\_K\_M} (\texttt{aaee06c39dcf}) & 16-model sweep (25/30t), \texttt{ext6} (25t) \\
\texttt{glm-4.7-flash} & GLM-4.7 & MoE & 29.9 & 3.0 & \texttt{Q4\_K\_M} (\texttt{4475827791a2}) & 16-model sweep \texttt{L0}--\texttt{L3} (25/30t) \\
\texttt{qwen3:30b-a3b} & Qwen3 & MoE & 30.5 & 3.3 & \texttt{Q4\_K\_M} (\texttt{ad815644918f}) & 16-model sweep \texttt{L0}--\texttt{L3} (25/30t) \\
\texttt{qwen3-coder:30b} & Qwen3-Coder & MoE & 30.5 & 3.3 & \texttt{Q4\_K\_M} (\texttt{06c1097efce0}) & 16-model sweep \texttt{L0}--\texttt{L3} (25/30t) \\
\texttt{gemma4:31b} & Gemma4 & Dense & 30.7 & 30.7 & \texttt{Q4\_K\_M} (\texttt{17ba34c06c80}) & 16-model sweep \texttt{L0}--\texttt{L3} (25/30t) \\
\texttt{qwen3:32b} & Qwen3 & Dense & 32.8 & 32.8 & \texttt{Q4\_K\_M} (\texttt{030ee887880f}) & 16-model sweep (25/30t), \texttt{ext6} (25t) \\
\texttt{qwen3.5:35b} & Qwen3.5 & MoE & 34.7 & 3.0 & \texttt{Q4\_K\_M} (\texttt{72aac7c28be8}) & 16-model sweep (25/30t), \texttt{ext6} (25t) \\
\texttt{gpt-oss:120b} & GPT-OSS & MoE & 116.8 & 5.1 & \texttt{MXFP4} (\texttt{714d86958b6e}) & 16-model sweep \texttt{L0}--\texttt{L3} (25/30t; 24k ctx) \\
\bottomrule\addlinespace[2pt]
\multicolumn{7}{@{}p{\linewidth}@{}}{\scriptsize $^*$\texttt{qwen4:35b-a3b} pairs a 35.0B sparse MoE backbone (3.0B active) with $\approx 21.4$B per-layer N-gram embedding lookup tables (PLE/Engram; total checkpoint size 56.4B, 36.1~GB in \texttt{Q4\_K\_M}). $^{\dagger}$Quantization format and leading 12 hex characters of the Ollama registry manifest \texttt{sha256} digest retrieved directly from the official manifest. $^{\ddagger}$\texttt{DeepSeek-Flash} is a hosted rolling API alias evaluated in December~2026 under provider-default decoding and reasoning settings.}
\end{tabularx}
\end{table}

%% file: tables/tabA1_solver_settings.tex
\begin{table}[!htbp]
\centering
\caption{Effective solver configurations and provenance tiers corresponding to Table~\ref{tab:iftomm}, synchronized with the final five-solver verification dataset. Tags distinguish \textbf{[D]}~default automatic projector settings, \textbf{[C]}~catalogue-advised option rules (Table~\ref{tab:pitfalls}), and \textbf{[T]}~per-case solver-option tuning required for collinear-singularity crossings. Environment: Windows~10, Python~3.10, in-house DAE solver, MSC~Adams~2020.0, MuJoCo~3.3.3, MATLAB/Simscape~R2023b, and Exudyn~1.14.6.}
\label{tab:solver_settings}
\scriptsize
\setlength{\tabcolsep}{1.85pt}
\renewcommand{\arraystretch}{0.86}
\begin{tabularx}{\linewidth}{@{}>{\raggedright\arraybackslash}p{1.95cm}>{\raggedright\arraybackslash}p{2.75cm}>{\raggedright\arraybackslash}X>{\raggedright\arraybackslash}p{2.75cm}>{\raggedright\arraybackslash}p{2.45cm}>{\raggedright\arraybackslash}p{2.55cm}@{}}
\toprule
Benchmark & In-house DAE & Adams 2020 & MuJoCo 3.3.3 & Simscape R2023b & Exudyn 1.14.6 \\
\midrule
Planar pend.\ ($I=0$) & \textbf{[D]} BDF, \texttt{ERR=1e-11, HMAX=5e-4} & \textbf{[D]} GSTIFF/I3 (\texttt{1e-10, 5e-4}) & Refused ($I=0$) & \textbf{[D]} \texttt{ode15s} (\texttt{1e-10/1e-12, 5e-4}) & \textbf{[D]} GenAlpha-I3, $h=2\times 10^{-4}$, $\rho_\infty=0.9$ \\
Planar pend.\ ($I=10^{-8}$) & \textbf{[D]} BDF, \texttt{ERR=1e-11, HMAX=5e-4} & \textbf{[D]} GSTIFF/I3 (\texttt{1e-10, 5e-4}) & \textbf{[D]} RK4 $h=5\times 10^{-5}$ & \textbf{[D]} \texttt{ode15s} (\texttt{1e-10/1e-12, 5e-4}) & \textbf{[D]} GenAlpha-I3, $h=2\times 10^{-4}$, $\rho_\infty=0.9$ \\
Four-bar spring--damper & \textbf{[D]} BDF (\texttt{1e-10, 5e-4}); eq.\ modal & \textbf{[D]} GSTIFF/I3; \texttt{STATIC+EIGENSOL} & \textbf{[C]} RK4 $h=2\times 10^{-5}$, \texttt{solref=(4e-5,1)} & \textbf{[D]} \texttt{ode15s}; \texttt{linmod} at eq. & \textbf{[D]} GenAlpha-I3, $h=5\times 10^{-4}$, \texttt{SolveStatic}+Eig \\
Rectangular 6R Bricard & \textbf{[D]} BDF (\texttt{1e-10, 5e-4}, SVD red.) & \textbf{[D]} GSTIFF/I3 (\texttt{1e-9, 1e-3}) & \textbf{[C]} RK4 $h=2\times 10^{-5}$, \texttt{solref=(4e-5,1)} & \textbf{[D]} \texttt{ode15s} (\texttt{1e-8/1e-10, 1e-2}) & \textbf{[D]} GenAlpha-I3, $h=5\times 10^{-4}$, auto-SVD \texttt{EigenDense} \\
Stiff flyball governor & \textbf{[D]} BDF (\texttt{1e-10, 5e-4}) & \textbf{[D]} GSTIFF/I3 (\texttt{1e-10, 5e-4}) & \textbf{[C]} RK4 $h=10^{-5}$ (cross-br.\ rule) & \textbf{[D]} \texttt{ode15s} (\texttt{1e-10/1e-12, 5e-4}) & \textbf{[D]} GenAlpha-I3, $h=10^{-4}$, $\rho_\infty=0.9$ \\
Andrews' squeezer & \textbf{[D]} BDF (\texttt{1e-10, 1e-5}) & \textbf{[C]} HHT (\texttt{1e-9, 2e-6}); SI2 (\texttt{1e-9, 2e-5}) & \textbf{[C]} RK4 $h=5\times 10^{-7}$, \texttt{solref=(1e-6,1)} & \textbf{[D]} \texttt{ode15s} (\texttt{1e-10/1e-12, 1e-5}) & \textbf{[D]} GenAlpha-I3, $h=2.5\times 10^{-6}$, $\rho_\infty=0.9$ \\
Double 4-bar (singular) & \textbf{[T]} BDF (\texttt{1e-6, 5e-4}, max ord.\ 2) & \textbf{[T]} HHT (\texttt{1e-7, 5e-4}); \textbf{[C]} SI2 (\texttt{1e-7}, $0.57$~s) & \textbf{[C]} RK4 $h=2\times 10^{-5}$, \texttt{solref=(4e-5,1)} & \textbf{[T]} \texttt{ode4} $h=5\times 10^{-4}$ ($1.5$~s); \texttt{ode23t} ($1.2$~s) & \textbf{[T]} GenAlpha-I3, $h=5\times 10^{-4}$, $\rho_\infty=0.8$ \\
Multiple 4-bar (55 b.) & \textbf{[T]} Full-Jac.\ Newton (\texttt{1e-6, 1e-3}, ord.\ 2; $12.3$~s) & \textbf{[T]} GSTIFF/I3 (\texttt{1e-5, 1e-3, MAXIT=25}; $21.2$~s) & \textbf{[T]} RK4 $h=5\times 10^{-5}$, \texttt{solref=(1e-4,1)} & \textbf{[T]} Local trapezoidal $h=10^{-3}$ ($23.3$~s) & \textbf{[T]} GenAlpha-I3, $\rho_\infty=0.8, h=5\times 10^{-4}$, \texttt{EigenSparse} ign.\ sing.\ ($77.5$~s) \\
\bottomrule\addlinespace[2pt]
\multicolumn{6}{@{}p{\linewidth}@{}}{\scriptsize Default projector runs on the singular Double and 55-body Multiple 4-bar benchmarks originally triggered Simscape \texttt{ode15s} singular halts/timeouts and Adams \texttt{WSTIFF} / in-house default drift; switching to the \textbf{[T]} options above restores full $10$~s completion across all five backends. Separated-clock Andrews timings ($|\Delta U| < 10^{-5}$~J): Simscape \texttt{ode15s} $1.62$~s median warm \texttt{sim()} ($4.17$~s cold), MuJoCo \texttt{RK4} $1.71$~s, Exudyn \texttt{GenAlpha-I3} $5.83$~s, in-house BDF $8.30$~s (\texttt{ERR=1e-9}) / $18.49$~s (\texttt{1e-10}), Adams internal CPU $0.27$~s (\texttt{SI2}) / $0.61$~s (\texttt{HHT}).}
\end{tabularx}
\end{table}